\documentclass[11pt]{article}

\usepackage[final]{acl}

\newcommand{\coderepourl}{https://github.com/znhoughton/novel-binom-prefs}
\newcommand{\anoncoderepourl}{https://anonymous.4open.science/r/novel-binom-prefs-9073/}

\newcommand{\aclmodename}{final}
\newcommand{\codefootnote}{%
  \ifnum\pdfstrcmp{\aclmodename}{review}=0
    \ifdefined\anoncoderepourl
      \footnote{All code and analyses in this paper can be found here: \url{\anoncoderepourl}.}%
    \else
      \footnote{All code and analyses will be released on acceptance; the link is
        omitted here to preserve double-blind review.}%
    \fi
  \else
    \ifdefined\coderepourl
      \footnote{All code and analyses in this paper can be found here: \url{\coderepourl}.}%
    \fi
  \fi}
\newcommand{\weightsfootnote}{%
  \ifnum\pdfstrcmp{\aclmodename}{review}=0
    \ifdefined\anonweightsrepourl
      \footnote{Model weights and checkpoints are released at \url{\anonweightsrepourl}.}%
    \else
      \footnote{A model-weights link is omitted here to preserve double-blind
        review; the weights and checkpoints are released.}%
    \fi
  \else
    \ifdefined\weightsrepourl
      \footnote{Model weights and checkpoints are released at \url{\weightsrepourl}.}%
    \fi
  \fi}

\usepackage{times}
\usepackage{latexsym}
\usepackage[T1]{fontenc}
\usepackage[utf8]{inputenc}
\DeclareUnicodeCharacter{0394}{\ensuremath{\Delta}}
\usepackage{textcomp}   
\usepackage{microtype}
\usepackage{inconsolata}

\usepackage{amsmath}
\usepackage{amssymb}

\usepackage{longtable}
\usepackage{booktabs}
\usepackage{array}     
\usepackage{calc}      
\usepackage{multirow}  

\usepackage{etoolbox}

\def\fnum@table{\tablename~\thetable}

\usepackage{float}

\usepackage{graphicx}
\makeatletter
\def\maxwidth{\ifdim\Gin@nat@width>\linewidth\linewidth\else\Gin@nat@width\fi}
\def\maxheight{\ifdim\Gin@nat@height>\textheight\textheight\else\Gin@nat@height\fi}
\def\fps@figure{htbp}
\makeatother

\IfFileExists{upquote.sty}{\usepackage{upquote}}{}  
\usepackage{fancyvrb}

\date{}

\makeatletter
\newsavebox\pandoc@box
\newcommand*\pandocbounded[1]{%
  \sbox\pandoc@box{#1}%
  \Gscale@div\@tempa{\linewidth}{\wd\pandoc@box}%
  \ifdim\@tempa\p@<\p@\scalebox{\@tempa}{\usebox\pandoc@box}\else#1\fi%
}
\makeatother

\providecommand{\tightlist}{%
  \setlength{\itemsep}{0pt}\setlength{\parskip}{0pt}}

\title{Emergent Abstract Word Order Preferences in Language Models and
Humans}

\author{
  Zachary Nicholas Houghton \\
      University of Oregon \\
        \texttt{znh@uoregon.edu}
     \And
  Kenji Sagae and Emily Morgan \\
      University of California, Davis \\
      }

\begin{document}
\maketitle

\begin{abstract}
The rise in usage of large language models has brought with it many
questions regarding how human-like their abilities are. One question is
to what extent they're actually learning anything aside from
surface-level probabilities of their training data. In the present study
we examine their abilities to learn abstract ordering preferences of
binomials in English (e.g., \emph{cats and dogs} vs.~\emph{dogs and
cats}). In Experiment 1, we extract the ordering preferences of 20
language models across five families on 444 binomials that are
unattested in Dolma, the Pile, and BabyLM, and demonstrate that most of
the models' ordering preferences for novel binomials are driven by
abstract preferences, though the preferences rest almost entirely on two
of the ten constraints. In Experiment 2, we compare these preferences to
human judgments for the same items and demonstrate that while language
models show systematic preferences, they are quite different from humans
at the level of individual constraints. Finally, in Experiment 3, we
track these preferences across training for seven models that publish
intermediate checkpoints.
\end{abstract}

\renewcommand{\topfraction}{0.9}
\renewcommand{\bottomfraction}{0.5}
\renewcommand{\textfraction}{0.07}
\renewcommand{\floatpagefraction}{0.7}
\setcounter{topnumber}{1}
\setcounter{bottomnumber}{1}
\setcounter{totalnumber}{2}
\floatplacement{figure}{tbp}

\section{Introduction}\label{introduction}

Whether large language models constitute human-like models of language
learning and processing has become a central and heavily debated
question in linguistics
\citep{bender2021dangers, bender2020climbing, houghton2025multi, piantadosi2023modern, piantadosi2022meaning, pluth2026mechanisticinterpretabilityasrmodels}.

Many of these debates have centered around the tradeoff between
computation and storage: how much are these models simply reproducing
from their training data vs.~how much of their productions are novel
utterances using learned linguistic patterns? On one hand, there is no
doubt that large language models store and reproduce large chunks of
language. In fact, OpenAI and Microsoft are even being sued by \emph{The
New York Times} for allegedly reproducing entire articles verbatim
\citep{NYT_v_OpenAI_2023}. This sentiment, that large language models
are simply copying language rather than learning anything meaningful,
has been echoed by linguists as well
\citep{bender2020climbing, bender2021dangers}.

Specifically, proponents of the ``LLMs as copycats'' argument have
pointed out that large language models are trained on orders of
magnitude more data than humans, so it is difficult to determine how
much of the text they generate is truly novel rather than reproduced
from their training data, especially since that data is typically not
publicly available. On the other hand, LLMs clearly learn at least some
linguistic patterns: \citet{mccoy2023much} demonstrated that GPT-2
generates well-formed novel words and syntactic structures, despite
copying extensively.

These debates have motivated a growing body of empirical work
\citep{ding-etal-2026-reading, mccoy2023much, houghton2025role, houghton2026holisticstorageverbupphrases, misra2024language},
but because training corpora are so large, it is often difficult to
verify that a test item was absent from training, and thus to
distinguish generalization from memorization. Thus in the present paper
we address this by taking an in-depth look at large language models'
abilities to learn abstract knowledge. Specifically, we examine the
ordering of novel binomials in English. Binomials are pairs of words of
the same part of speech joined by a conjunction (e.g., \emph{bishops and
seamstresses}, \emph{abused and neglected}); in the present study we
focus on Noun \emph{and} Noun binomials. The two words in a binomial can
be reordered without affecting the meaning of the phrase to a great
extent (e.g., \emph{bishops and seamstresses} vs.~\emph{seamstresses and
bishops}). Despite this, humans have varying preferences for the
ordering of the nouns in binomials
\citep{morgan2015modeling, morgan2016abstract, morgan2024productive}.
For example, humans prefer \emph{bread and butter} more than
\emph{butter and bread}. On the other hand, humans tend not to have a
strong preference for \emph{pizza and wolf} over \emph{wolf and pizza}
(or vice versa). Binomials are a useful test case because there is
evidence demonstrating that human ordering preferences are driven by
abstract preferences, such as a preference for short words first
\citep{morgan2016abstract}. Examining novel binomials therefore gives
insight into whether LLMs learn abstract preferences similar to humans.

Our specific contributions are as follows:

\begin{itemize}
\tightlist
\item
  We create a set of 444 binomials that are unattested in Dolma
  \citep{soldainiDolmaOpenCorpus2024}, the Pile, and the BabyLM corpus.
\item
  In Experiment 1, we examine whether 20 models spanning 5 families
  learn abstract preferences for binomials they have never encountered
  before.
\item
  In Experiment 2, we elicit human judgments for the same materials in
  order to examine whether the models' preferences match them.
\item
  In Experiment 3, we examine the same questions at different stages of
  training for seven models that publish intermediate checkpoints.
\end{itemize}

\section{Background and Related Work}\label{background-and-related-work}

\subsection{Abstractions in Large Language
Models}\label{abstractions-in-large-language-models}

The evidence for learned abstractions in large language models is
extremely mixed
\citep{haley2020bert, li2021neural, lasri2022subject, li2023assessing, houghton2026everyone, houghton2026exemplarsdisguisepure}.
For example, \citet{haley2020bert} demonstrated that many of the BERT
models are not able to reliably determine the plurality of novel words.

On the other hand, \citet{lasri2022subject} demonstrated that BERT
generalizes subject-verb agreement to novel and semantically incoherent
sentences (e.g., \emph{colorless green ideas sleep furiously}): when the
verb is masked, BERT still assigns higher probability to its correct
inflection. Additionally, \citet{li2023assessing} demonstrated that BERT
uses abstract knowledge to predict subject-verb and object-past
participle agreement in French.

Research using other language models has yielded similar results. For
example, \citet{misra2024language} found that language models trained on
a human-scale amount of data learn the Article Adjective Numeral Noun
construction (AANN, e.g., \emph{a beautiful five days}) even without
AANNs in their training, by generalizing across similar constructions
such as \emph{a few days}.

Similarly, \citet{houghton2026everyone} found that while part of a
word's representation is specific to its context, a large part is
abstract: for example, part of the representation of \emph{walk} in verb
contexts is shared across all verb contexts, and part is shared across
every context in which the word occurs.

Most relevant to the present study are studies of ordering preferences.
\citet{houghton2025role} demonstrated that LLMs' ordering preferences
for binomials they've experienced before are driven exclusively by their
experience with them rather than abstract preferences. Similarly,
\citet{jumelet2026blackbigboxestracing} examined ordering preferences
for adjectives (e.g., \emph{big black box} vs.~\emph{black big box}),
finding that n-gram statistics from the training data explain much of
the models' behavior, although Pythia also orders adjective pairs
correctly before it has encountered them in training. Thus there is
specific reason to question whether LLMs learn abstract ordering
preferences, though both studies fail to test whether fully trained
models generalize to items absent from their training data:
\citet{houghton2025role} tested only attested binomials, and
\citet{jumelet2026blackbigboxestracing} could test unseen pairs only at
early checkpoints.

\subsection{Abstractions in Humans}\label{abstractions-in-humans}

Most theories of language learning posit that humans leverage a
remarkable ability to learn linguistic patterns beyond simple
memorization. For example, when presented with a novel noun, children
are able to consistently produce the proper plural form of that noun
\citep{berko1958child}. Similarly, children are able to leverage
similarities across different contexts to learn a word's general meaning
\citep{yu2007rapid}.

Further, there is a great deal of evidence for abstract representations
from the priming literature, where researchers have demonstrated that
different sentences sharing the same syntactic structure
\citep{bock1986syntacticpersistencelanguage} or the same semantic
structure \citep{meyer1971facilitationrecognizingpairs} facilitate the
processing of other sentences with that same structure.

With respect to binomials specifically, several studies have shown that
human ordering preferences for binomials are driven, at least in part,
by abstract ordering preferences
\citep{morgan2016abstract, morgan2015modeling, morgan2024productive}.
For example, \citet{morgan2016abstract} coded binomials for a variety of
semantic, phonological, and metrical constraints
\citep{benor2006chicken} and found that these abstract constraints, such
as a preference to place short words first, predict human ordering
preferences even after accounting for relative frequency.

\subsection{Present Study}\label{present-study}

In the present study we examine whether large language models are simply
copying their input, or whether they are behaving more similarly to
humans and learning abstract linguistic patterns. We extend
\citet{houghton2025role} by examining \textbf{novel binomials}, which
the models cannot have memorized, since they had no experience with
them. We use binomials as a test case because humans' ordering
preferences for binomials are driven by various systematic lexical,
semantic, phonological, and metrical constraints. This holds true even
for novel binomials \citep{morgan2016abstract}. While binomials are a
single linguistic construction, they are well studied in the linguistics
literature
\citep{houghton2024frequencydependentpreferenceextremity, morgan2016abstract, benor2006chicken}
and thus provide strong human baselines that we can compare the models'
performance to.

\section{Datasets}\label{sec-datasets}

\subsection{Novel binomials}\label{novel-binomials}

We first created a set of novel binomials by constructing
naturalistic-sounding binomials\footnote{We use real words rather than
  nonce words because most of the constraints are semantic (e.g., power
  and cultural centrality), and a nonce word has no meaning to code them
  on. For the same reason we constructed the binomials by hand rather
  than pairing nouns at random: random pairs are often nonsensical, and
  constraints such as power require a meaningful relationship between
  the two nouns.} and then searching Dolma v1.7, BabyLM, and the Pile
\citep[using the infini-gram index,][]{Liu2024InfiniGram} to confirm
that neither ordering of the phrase appeared in any of them, regardless
of capitalization. Altogether, this left us with 444 novel binomials,
such as \emph{bumblebees and leopards}, \emph{chancellors and
commoners}, and \emph{earthquakes and ravines}.

GPT-2's WebText and the OLMo-2 and OLMo-3 training mixes are not
indexed, and Qwen3's training data is not disclosed, so for those nine
models novelty rests on absence from Dolma v1.7, the Pile, and BabyLM
jointly rather than on their own training data.\codefootnote{}

\subsection{Abstract ordering
preferences}\label{abstract-ordering-preferences}

The first author and a research assistant coded each binomial for the
lexical, semantic, phonological, and metrical constraints used in
\citet{morgan2016abstract} (a full breakdown of each constraint is given
in Appendix~\ref{app-constraint-defs}). Any disagreements were resolved
by discussion. These constraints were then combined into a single
abstract preference using the constraint weights from the logistic
regression component of \citet{morgan2015modeling}'s hierarchical
Bayesian model. The abstract preference is therefore a measure of what
we would predict humans to prefer for a given binomial if they had no
prior experience with it. We use the alphabetical ordering (\emph{A and
B}) as a neutral reference order: each constraint is coded with respect
to the alphabetical ordering, and the weighted sum of the constraints is
passed through the logistic function. The resulting abstract preference
therefore falls between 0 and 1, with values closer to 1 indicating a
preference for the alphabetical ordering and values closer to 0 a
preference for the nonalphabetical ordering. In all analyses we center
it at 0.5, so that zero indicates no preference for either ordering.
Iconicity is zero for every item in our set and is therefore dropped
from models that estimate constraints individually.

\subsection{Corpus bigram log-odds}\label{sec-bigram}

We also calculated the bigram frequencies for each binomial ordering, in
order to rule out bigram statistics as driving the models' preferences.
We operationalize the bigram frequencies as the log odds ratio of the
component bigrams in alphabetical ordering to nonalphabetical ordering
(Equation~\ref{eq-bigram}), estimated using the corpus that the model
was trained on when it is available, and using Dolma
otherwise.\footnote{This is equivalent to the log odds of the
  alphabetical ordering (\(w_1\) \emph{and} \(w_2\)) to the
  nonalphabetical ordering (\(w_2\) \emph{and} \(w_1\)) under a bigram
  model. Under a bigram model,
  \(p(w_1\,\text{and}\,w_2) = \frac{C(w_1\,\text{and})\,C(\text{and}\,w_2)}{N\,C(\text{and})}\),
  where \(N\) is the corpus size. Since \(N\) and \(C(\text{and})\) are
  the same for both orderings, they cancel, leaving only the component
  bigram counts.} We also added a 0.5 pseudocount, which matters only
for BabyLM: 70 of our items have a component bigram count of zero,
whereas every component bigram is attested in both Dolma and the Pile.

\begin{flalign}
\text{BigramLogOdds}
  &= \log C(w_{1}\,\text{and})
  && \nonumber \\[-3pt]
&\quad + \log C(\text{and}\,w_{2})
  && \nonumber \\[-3pt]
&\quad - \log C(w_{2}\,\text{and})
  && \nonumber \\[-3pt]
&\quad - \log C(\text{and}\,w_{1})
  && \label{eq-bigram}
\end{flalign}

\section{Experiment 1: Novel Binomial
Preferences}\label{experiment-1-novel-binomial-preferences}

\subsection{Methods}\label{methods}

\subsubsection{Language model
predictions}\label{language-model-predictions}

We extracted language model predictions for 20 models from 5 families:
four GPT-2 models from 124M to 1.5B parameters
\citep{radford2019language}, seven Pythia models from 70M to 6.9B
\citep{biderman2023pythia}, three Qwen3 models from 1.7B to 8B
\citep{yang2025qwen3}, OLMo-7B \citep{groeneveld2024olmo}, OLMo-2 1B
\citep{olmo20242} and OLMo-3 7B \citep{olmo2026olmo3}, and three OPT
models \citep{zhang2022opt} that we trained ourselves on the 100M-word
BabyLM corpus \citep{warstadt-etal-2023-findings} at 125M, 350M, and
1.3B parameters. The full list is in Appendix~\ref{app-models}.

For each binomial, the probability of the alphabetical form, \emph{A and
B}, was calculated as the product of the model's predicted probability
of each word in the binomial, conditioned on the prior context
\citep[following][]{houghton2025role}. We then calculated the log odds
ratio of the probability of the alphabetical form to the probability of
the nonalphabetical form, to obtain a single value representing the
ordering preference for each binomial.

In order to minimize the effects of context, each binomial's ordering
preference was calculated in 51 different contexts (e.g., \emph{The
conversation drifted toward the} \_\_\_, \emph{Every now and then}
\_\_\_, \emph{I once heard someone bring up the} \_\_\_). The context is
identical in both orderings and so cancels in the difference.

\subsubsection{Analyses}\label{analyses}

For each LLM, we fit four Bayesian linear mixed-effects models in
\emph{brms} \citep{burkner2017brms} with weakly informative priors.

For all analyses, the dependent variable is LogOdds(AandB). Our
independent variable in the first analysis is the abstract ordering
preference for each binomial (AbsPref, Equation~\ref{eq-m1}); in the
second it is the individual constraints that went into the abstract
preference (Equation~\ref{eq-m2}). In order to rule out bigram
probabilities as driving the models' preferences, we fit each of these a
second time with the binomial's bigram log odds added as a predictor,
giving four analyses per model. To estimate the effect across language
models as a group, we also fit the bigram-controlled version of
Equation~\ref{eq-m1} to all 20 models at once (Equation~\ref{eq-m3}),
with by-model random intercepts and slopes for abstract preference and
bigram log odds, and by-item random intercepts. For tractability, this
pooled model is fit to each model's preference for each item averaged
across the 51 prompts; the per-model analyses retain prompt-level random
effects. The per-model analyses use maximal random-effects structure
\citep{barr2013random}, and the pooled model places exponential(1)
priors on its by-model standard deviations. Unlike the abstract
preference, which is a single predictor, the individual constraints are
correlated with one another. We therefore calculated the variance
inflation factor for each constraint; all are below 5
\citep{james2021introduction}, with the largest being 3.07 for Lapse, so
we retain all of them (Appendix~\ref{app-vif}).

\begin{flalign}
&\text{LogOdds}(\text{AandB}) \sim \text{AbsPref}
  && \nonumber \\[-3pt]
&\qquad + (\text{AbsPref} \mid \text{prefix})
  && \nonumber \\[-3pt]
&\qquad + (1 \mid \text{Item})
  && \label{eq-m1} \\[4pt]
&\text{LogOdds}(\text{AandB}) \sim \text{Form} + \text{Percept}
  && \nonumber \\[-3pt]
&\qquad + \text{Culture} + \text{Power} + \text{Intense}
  && \nonumber \\[-3pt]
&\qquad + \text{Freq} + \text{Len} + \text{Lapse} + \text{BStress}
  && \nonumber \\[-3pt]
&\qquad + (\text{Form} + \dots + \text{BStress} \mid \text{prefix})
  && \nonumber \\[-3pt]
&\qquad + (1 \mid \text{Item})
  && \label{eq-m2} \\[4pt]
&\text{LogOdds}(\text{AandB}) \sim \text{AbsPref} + \text{BigramLogOdds}
  && \nonumber \\[-3pt]
&\qquad + (\text{AbsPref} + \text{BigramLogOdds} \mid \text{model})
  && \nonumber \\[-3pt]
&\qquad + (1 \mid \text{Item})
  && \nonumber \\[-3pt]
&\sigma \sim (1 \mid \text{model})
  && \label{eq-m3}
\end{flalign}

\subsection{Results}\label{results}

\begin{figure}

\centering{

\pandocbounded{\includegraphics[keepaspectratio]{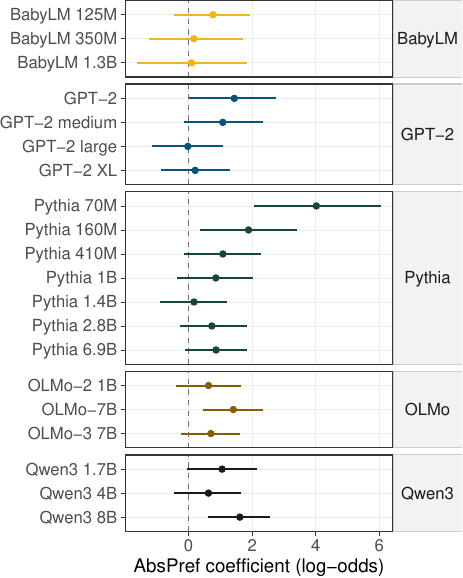}}

}

\caption{\label{fig-abspref}Abstract preference coefficient per model
from the bigram-controlled model, with 95\% credible intervals.}

\end{figure}%

The results are visualized in Figure~\ref{fig-abspref} and
Figure~\ref{fig-constraints}. Full per-model estimates are reported in
Appendix~\ref{app-abspref}. Abstract preference is positive in 19 of the
20 models, even after controlling for bigram statistics.

We refer to an effect as meaningful when its 95\% interval excludes
zero; where the interval includes zero, we also report the percentage of
posterior samples greater than zero
\citep[following][]{houghtonTaskdependentConsequencesDisfluency2024}.
The effect is meaningful in 5 models. Fitting all 20 models together,
with model as a random effect, the population-level effect of abstract
preference is meaningful (1.10 {[}0.50, 1.73{]};
Appendix~\ref{app-abspref-pooled}).

\begin{figure}

\centering{

\pandocbounded{\includegraphics[keepaspectratio]{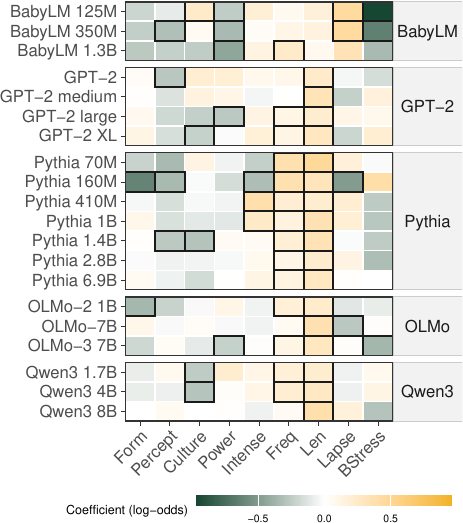}}

}

\caption{\label{fig-constraints}Per-constraint coefficients from the
bigram-controlled model. Outlined cells have a 95\% interval excluding
zero.}

\end{figure}%

The results of the individual constraint analysis demonstrate that the
abstract preferences are driven by a few constraints. The estimates for
length and lexical frequency are positive in all 20 models, the
direction the human-derived weights predict. The effect of length is
meaningful in 17 models, and the effect of frequency is meaningful in
14.\footnote{The effect of length is, interestingly, not a proxy for the
  number of tokens: it remains positive in every model even with token
  count included as a predictor (see Appendix~\ref{app-tok}).} No other
constraint approaches this. Perceptual markedness runs the other way:
its estimate is \emph{negative} in 17 models and meaningful in 4, all
negative, against a positive weight of 0.249 in
\citet{morgan2015modeling}. This negative effect, however, appears only
once the other constraints are controlled for. On its own, perceptual
markedness is essentially unrelated to the models' preferences (median
item-level correlation of \(-0.02\)), and it is correlated with
frequency (\emph{r} = 0.22), which strongly predicts the models'
preferences. The constraints carrying the most weight in the human
model, cultural centrality at 0.418 and stress at 0.360, are
inconsistent in sign: cultural centrality is meaningful in only 5
models, and stress in only 3. Per-constraint estimates for all 20
models, with and without the bigram control, are reported in
Appendix~\ref{app-constraints}.

\subsection{Discussion}\label{discussion}

The results in Experiment 1 demonstrate that most of the models we
tested have learned abstract ordering preferences for novel binomials.
The effect is positive in nearly every model even with bigram statistics
controlled, and the pooled model shows that it holds for language models
as a group, not only for the individual models in which it is clearest.

The constraint-level results qualify that conclusion substantially. The
abstract preference these models exhibit rests almost entirely on length
and lexical frequency, while the constraints that carry the most weight
in \citet{morgan2015modeling}, cultural centrality and stress, show
little effect in most models and are inconsistent in sign.

It is interesting that the models show such a consistent sensitivity to
the length constraint, since language models do not have direct access
to word length: their input is tokenized, and the number of tokens in a
word is only loosely related to its length (Appendix~\ref{app-tok}). We
measure length in syllables, following \citet{morgan2015modeling}, but
syllable count is correlated with other measures of length such as
phoneme and letter count, so it is unclear which factors the models are
sensitive to.

Altogether, there is some evidence that the models have learned abstract
ordering preferences that resemble human ones, but these preferences are
driven by non-semantic lexical properties, namely length and frequency.
This contrasts with human preferences, in which semantic constraints
such as cultural centrality carry more weight
\citep{morgan2015modeling}.

Human ordering preferences for binomials are well studied, and the
constraint weights in \citet{morgan2015modeling} are well established.
As a result, Experiment 1 already provides a great deal of insight into
how the ordering preferences of models differ from those of humans.
Nonetheless, our binomials differ from those used to estimate those
weights, so in Experiment 2 we collect human judgments for our
binomials.

\section{Experiment 2: Human
Judgments}\label{experiment-2-human-judgments}

\subsection{Methods}\label{methods-1}

\subsubsection{Procedure}\label{procedure}

Participants completed a two-alternative forced choice task, choosing
the ordering that reads as more natural. Items and the two orderings
were both presented in randomized order. The side on which the
alphabetical ordering appeared was randomized on each trial, so that on
average each ordering appeared equally often on each side.

\subsubsection{Analyses}\label{analyses-1}

We model the human preferences (the binary choice) as a function of
abstract preferences (Equation~\ref{eq-humanm1}) and of the individual
constraints (Equation~\ref{eq-humanm2}), controlling for trial number
and which side the alphabetical ordering was shown on.\footnote{Participants
  favor whichever ordering appeared on the right. Because the side of
  the alphabetical ordering was randomized on each trial, this bias does
  not affect the results.} Finally, to test whether the language models'
preferences predict human preferences directly, we fit
Equation~\ref{eq-humanm3} once for each language model, with that
model's preference for each binomial, averaged across prompts, as the
predictor. Each model's preferences are divided by their standard
deviation across items, so that the coefficients are comparable across
models while zero still marks no preference. Additionally, we use
maximal random effects \citep{barr2013random}:

\begin{flalign}
\text{HumanPref}
  &\sim \text{AbsPref} + \text{trial} + \text{side}
  && \nonumber \\[-3pt]
&\quad + (\text{AbsPref} + \text{trial}
  && \nonumber \\[-3pt]
&\qquad\quad + \text{side} \mid \text{Participant})
  && \nonumber \\[-3pt]
&\quad + (1 \mid \text{Item})
  && \label{eq-humanm1} \\[4pt]
\text{HumanPref}
  &\sim \text{Form} + \text{Percept} + \text{Culture}
  && \nonumber \\[-3pt]
&\quad + \text{Power} + \text{Intense} + \text{Freq}
  && \nonumber \\[-3pt]
&\quad + \text{Len} + \text{Lapse} + \text{BStress}
  && \nonumber \\[-3pt]
&\quad + \text{trial} + \text{side}
  && \nonumber \\[-3pt]
&\quad + (\text{Form} + \dots + \text{BStress}
  && \nonumber \\[-3pt]
&\qquad\quad + \text{trial} + \text{side} \mid \text{Participant})
  && \nonumber \\[-3pt]
&\quad + (1 \mid \text{Item})
  && \label{eq-humanm2} \\[4pt]
\text{HumanPref}
  &\sim \text{LogOdds}(\text{AandB})
  && \nonumber \\[-3pt]
&\quad + (\text{LogOdds}(\text{AandB}) \mid \text{Participant})
  && \nonumber \\[-3pt]
&\quad + (1 \mid \text{Item})
  && \label{eq-humanm3}
\end{flalign}

\subsubsection{Participants}\label{participants}

We collected judgments from 220 participants. We included 10 attention
checks consisting of frozen binomials. These are attested binomials,
such as \emph{bread and butter} and \emph{odds and ends}, that occur in
one ordering more than 98\% of the time and at least 40,000 times in
total in the Google Books \emph{n}-grams corpus
\citetext{\citealp{lin-etal-2012-syntactic}; \citealp[counts
from][]{morgan2016abstract}}. Participants were required to order at
least 8 of the 10 in their conventional ordering in order to be included
(Appendix~\ref{app-checks}). We excluded 50 participants on that
criterion. This left a median of 57 judgments per item, with every one
of the 444 items judged at least 41 times. All participants completed an
IRB-approved consent form before participating and were given course
credit or extra credit in exchange for their participation.

\subsection{Results}\label{results-1}

Full results are in Table~\ref{tbl-human-full}. Abstract preference has
a meaningful positive effect on human ordering preferences (0.845), in
the direction \citet{morgan2016abstract} report, even for novel
binomials.

At the level of individual constraints, length dominates (0.303), as it
does for the language models. Beyond length, however, the picture
diverges sharply from the language models in Experiment 1. People place
the formally marked word first and the word with final stress second,
both against the direction of \citet{morgan2015modeling} (\(-0.176\) and
\(-0.167\)), and power (0.112) and cultural centrality (0.079) have
meaningful positive effects. Frequency, which is one of the strongest
constraints in the language models, is positive in people too but much
smaller (0.028; while the CI crosses zero, 97.4\% of posterior samples
are greater than zero), as is intensity (0.050; while the CI crosses
zero, 93.5\% of posterior samples are greater than zero). Perceptual
markedness is positive but small (0.036; while the CI crosses zero,
86.5\% of posterior samples are greater than zero).

Finally, human preferences are somewhat predicted by LLM ordering
preferences (Appendix~\ref{app-human}), with a positive coefficient in
18 of 20 models, meaningful in 13, though the effects are small. The
seven models without a meaningful effect are the four GPT-2 models and
the three BabyLM models, none of which has a meaningful negative effect.

\begin{table}[t]

\centering{

\centering\begingroup\fontsize{8}{10}\selectfont

\begin{tabular}[t]{lrrrr}
\toprule
Term & Est. & Q2.5 & Q97.5 & \% $> 0$\\
\midrule
\addlinespace[0.3em]
\multicolumn{5}{l}{\textbf{AbsPref}}\\
\hspace{1em}Intercept & 0.014 & $-$0.054 & 0.082 & 66.1\\
\hspace{1em}AbsPref & 0.845 & 0.497 & 1.206 & \\
\hspace{1em}Trial & 0.008 & $-$0.021 & 0.038 & 70.8\\
\hspace{1em}Side & $-$0.106 & $-$0.188 & $-$0.020 & \\
\addlinespace[0.3em]
\multicolumn{5}{l}{\textbf{Constraints}}\\
\hspace{1em}Intercept & 0.066 & 0.005 & 0.129 & \\
\hspace{1em}Form & $-$0.176 & $-$0.258 & $-$0.094 & \\
\hspace{1em}Percept & 0.036 & $-$0.026 & 0.097 & 86.5\\
\hspace{1em}Culture & 0.079 & 0.021 & 0.139 & \\
\hspace{1em}Power & 0.112 & 0.035 & 0.189 & \\
\hspace{1em}Intense & 0.050 & $-$0.013 & 0.114 & 93.5\\
\hspace{1em}Freq & 0.028 & 0.000 & 0.057 & 97.4\\
\hspace{1em}Len & 0.303 & 0.230 & 0.381 & \\
\hspace{1em}Lapse & 0.034 & $-$0.036 & 0.102 & 83.5\\
\hspace{1em}BStress & $-$0.167 & $-$0.290 & $-$0.048 & \\
\hspace{1em}Trial & 0.005 & $-$0.026 & 0.036 & 63.0\\
\hspace{1em}Side & $-$0.119 & $-$0.204 & $-$0.029 & \\
\bottomrule
\end{tabular}
\endgroup{}

}

\caption{\label{tbl-human-full}Human model results. Est. is the
posterior median and Q2.5 and Q97.5 bound the 95\% credible interval.
The final column reports the percentage of posterior samples greater
than zero, given only where the interval includes zero.}

\end{table}%

\subsection{Discussion}\label{discussion-1}

The results of Experiment 2 demonstrate that while language models learn
abstract preferences, they differ substantially from humans at the level
of individual constraints.\footnote{Note also that while 2AFC may be a
  measure of comprehension, human production measures match
  comprehension measures well for binomials across the frequency
  spectrum \citep{morgan2024productive}. 2AFC is also the standard
  measure of binomial ordering preferences, and a model of binomial
  ordering estimated from corpus data predicts human 2AFC preferences
  \citep{morgan2016abstract}.} Humans' preferences are driven much more
by semantic constraints such as power and cultural centrality, while
models' preferences are driven by surface-level lexical properties such
as frequency and length.

\section{Experiment 3: Preferences Across
Training}\label{experiment-3-preferences-across-training}

\subsection{Methods}\label{methods-2}

\subsubsection{Procedure}\label{procedure-1}

Experiments 1 and 2 measure preferences at the end of training, which
leaves open the question of when these preferences are learned. We
therefore calculated ordering preferences for binomials at intermediate
checkpoints for the families that publish them, using the same items,
prompts, and measure as Experiment 1.

We analyze seven of the models that have publicly available checkpoints:
the three BabyLM models, the three Pythia models of comparable scale,
and one of the OLMo models. Checkpoints are sampled log-uniformly over
training steps, since the interesting changes occur early, and are
converted to tokens seen so that models on different schedules are
comparable.

\subsubsection{Analyses}\label{analyses-2}

In order to examine the trajectory of learning across training, we fit
Equation~\ref{eq-m1} separately at each checkpoint, and compare those
estimates across training. The trend line in Figure~\ref{fig-trajectory}
is a spline smooth of those per-checkpoint estimates, fit separately for
each model; it summarizes the points rather than contributing a result
of its own.

To examine how each individual constraint changes across training, we
additionally fit a generalized additive model
\citep[GAM,][]{wood2017generalized} per LLM, with LogOdds(AandB) as the
dependent variable, a smooth over tokens seen for each constraint
\emph{c}, and random intercepts for prefix and item. Models were fit
with \texttt{bam()} from the \emph{mgcv} package \citep{wood2011fast}
using five basis functions per smooth:

\begin{flalign}
\text{LogOdds}(\text{AandB})
  &\sim s(\text{tokens})
  && \nonumber \\[-3pt]
&\quad + \textstyle\sum_{c} s(\text{tokens}, \text{by}{=}c)
  && \nonumber \\[-3pt]
&\quad + s(\text{prefix}, \text{bs}{=}\texttt{"re"})
  && \nonumber \\[-3pt]
&\quad + s(\text{Item}, \text{bs}{=}\texttt{"re"})
  && \label{eq-gam}
\end{flalign}

\subsection{Results}\label{results-2}

\begin{figure}

\centering{

\pandocbounded{\includegraphics[keepaspectratio]{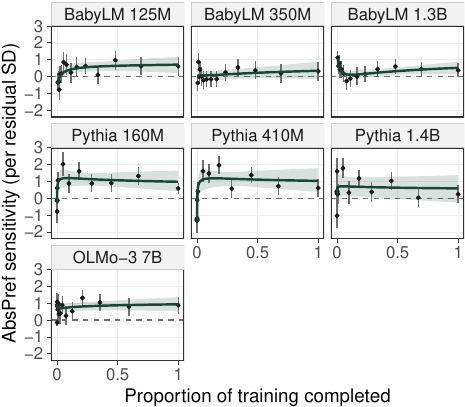}}

}

\caption{\label{fig-trajectory}Abstract preference sensitivity across
training: per-checkpoint estimates (95\% intervals) and the fitted
trajectory.}

\end{figure}

Our results are visualized in Figure~\ref{fig-trajectory} and
Figure~\ref{fig-constraint-trajectory}. Full results of the brms and GAM
models can be found in Appendices~\ref{app-exp3-brms} and~\ref{app-gam},
respectively. Unsurprisingly, the Pythia and OLMo models show earlier
sensitivity to abstract preferences than the BabyLMs: the x-axis is
proportion of training, so at 25\% of training the OLMo and Pythia
models have seen orders of magnitude more data.

Turning to the individual constraints, length and frequency are the only
two that end positive in every model
(Figure~\ref{fig-constraint-trajectory}). Length begins near zero and
rises in all 7; frequency rises in 6 of them, the exception being OLMo-3
7B, which already shows a positive frequency effect at its first trained
checkpoint and declines from there. No other constraint is consistent
across models.

\begin{figure}

\centering{

\pandocbounded{\includegraphics[keepaspectratio]{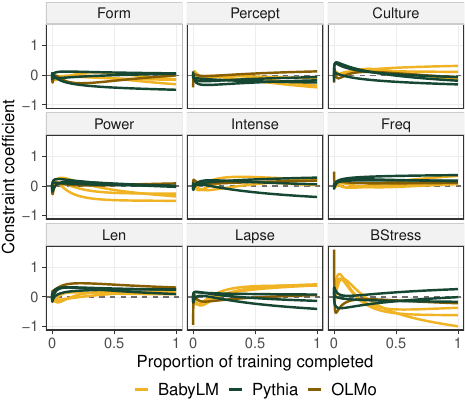}}

}

\caption{\label{fig-constraint-trajectory}Each constraint's coefficient
across training, one curve per model (Equation~\ref{eq-gam}).}

\end{figure}%

\subsection{Discussion}\label{discussion-2}

Our results demonstrate that where abstract preference develops, it
develops early and then changes little. This is consistent with the two
constraints that carry the preference being length and frequency: both
are available from the earliest stages of distributional learning, and
neither requires the kind of accumulated semantic knowledge that might
take a full training run to build.

\section{Conclusion}\label{conclusion}

Our results provide evidence that most language models are not simply
copying their input, but are learning systematic preferences from their
training data. The effect of abstract preference on LLM ordering
preferences is positive in nearly every model even with corpus bigram
statistics controlled, across five families and two orders of magnitude
of scale, and it holds for the models as a group.

There are two important caveats. First, the preference is driven almost
entirely by two constraints, length and frequency, while the semantic
constraints that carry the most weight in the human-derived model show
little to no effect. Second, and more broadly, while the models learn
some human-like abstract preferences, they are overall not generalizing
the way humans do. Humans in our experiment order binomials by length,
formal markedness, stress, power, and cultural centrality, with a
smaller effect of frequency; the models order them by length and
frequency. This holds across five model families and two orders of
magnitude of scale, so it does not appear to be specific to one family
or to be resolved by scale within the range we tested.

One possible explanation for why the models rely on frequency and length
while humans also rely on semantic constraints lies in how directly each
constraint is reflected in text. Frequency is directly reflected in the
distributional statistics a language model is trained on, whereas power,
formal markedness, and cultural centrality, while potentially also
learnable from those statistics, are likely much harder to extract from
text. Length is harder to account for, since the models do not have
direct access to it; we leave this to future work.

Finally, our results may appear to contradict \citet{houghton2025role},
who found no effect of abstract preferences in language models. However,
\citet{houghton2025role} examined \emph{attested} binomials, whereas we
examined \emph{novel} ones. Together, the results suggest that language
models learn abstract preferences but, for attested binomials, instead
reproduce the ordering in their training.

\section{Limitations}\label{limitations}

The primary limitation is that we only test a single construction in
this paper (binomials) and in only one language (English). While it is
possible that abstract ordering preferences for binomials differ from
other constructions, binomials are well understood in the human
linguistics literature and thus make a good test case for our analyses.
We look forward to expanding this work to additional languages and
additional constructions in future work.

Two further limitations concern our materials. First, novelty for nine
of the 20 models rests on absence from Dolma v1.7, the Pile, and BabyLM
jointly rather than on their own training data: GPT-2's WebText and the
OLMo-2 and OLMo-3 training mixes are not indexed, and Qwen3's training
data is not disclosed. For the remaining 11 models we can point to the
corpus they were actually trained on. Second, the constraints are
correlated across our item set, with the largest pairwise correlation at
0.72 and variance inflation factors reaching 3.07. Collinearity inflates
intervals rather than biasing estimates, but it does mean that an
individual constraint's coefficient is partialled against the others,
and three constraints that are positively associated with model
preference on their own carry negative coefficients in the joint model.

\renewcommand{\bibsection}{}
\bibliography{references.bib}

@article{berko1958child,
  title={The child's learning of {English} morphology},
  author={Berko, Jean},
  journal={Word},
  volume={14},
  number={2-3},
  pages={150--177},
  year={1958},
  publisher={Taylor \& Francis}
}

@article{benor2006chicken,
  title={The chicken or the egg? {A} probabilistic analysis of {English} binomials},
  author={Benor, Sarah Bunin and Levy, Roger},
  journal={Language},
  pages={233--278},
  year={2006},
  publisher={JSTOR}
}

@article{morgan2016abstract,
  title={Abstract knowledge versus direct experience in processing of binomial expressions},
  author={Morgan, Emily and Levy, Roger},
  journal={Cognition},
  volume={157},
  pages={384--402},
  year={2016},
  publisher={Elsevier}
}

@inproceedings{morgan2015modeling,
  title={Modeling idiosyncratic preferences: How generative knowledge and expression frequency jointly determine language structure},
  author={Morgan, Emily and Levy, Roger},
  booktitle={Proceedings of the 37th Annual Meeting of the Cognitive Science Society},
  volume={37},
  year={2015},
  url={https://escholarship.org/uc/item/7rm1r6jh}
}

@article{morgan2024productive,
  title={Productive knowledge and item-specific knowledge trade off as a function of frequency in multiword expression processing},
  author={Morgan, Emily and Levy, Roger},
  journal={Language},
  volume={100},
  number={4},
  pages={e195--e224},
  year={2024},
  publisher={Linguistic Society of America}
}

@article{radford2019language,
  title={Language Models are Unsupervised Multitask Learners},
  author={Radford, Alec and Wu, Jeff and Child, Rewon and Luan, David and Amodei, Dario and Sutskever, Ilya},
  journal={OpenAI Blog},
  volume={1},
  number={8},
  pages={9},
  year={2019}
}

@article{burkner2017brms,
  title={brms: An {R} package for {Bayesian} multilevel models using {Stan}},
  author={B{\"u}rkner, Paul-Christian},
  journal={Journal of Statistical Software},
  volume={80},
  pages={1--28},
  year={2017}
}

@article{misra2024language,
  title={Language models learn rare phenomena from less rare phenomena: The case of the missing {AANNs}},
  author={Misra, Kanishka and Mahowald, Kyle},
  journal={arXiv preprint arXiv:2403.19827},
  year={2024}
}

@inproceedings{bender2021dangers,
  title={On the dangers of stochastic parrots: Can language models be too big?},
  author={Bender, Emily M and Gebru, Timnit and McMillan-Major, Angelina and Shmitchell, Shmargaret},
  booktitle={Proceedings of the 2021 ACM conference on fairness, accountability, and transparency},
  pages={610--623},
  year={2021}
}

@inproceedings{haley2020bert,
  title={This is a {BERT}. {N}ow there are several of them. {C}an they generalize to novel words?},
  author={Haley, Coleman},
  booktitle={Proceedings of the Third BlackboxNLP Workshop on Analyzing and Interpreting Neural Networks for NLP},
  pages={333--341},
  year={2020}
}

@article{mccoy2023much,
  title={How much do language models copy from their training data? {E}valuating linguistic novelty in text generation using {RAVEN}},
  author={McCoy, R Thomas and Smolensky, Paul and Linzen, Tal and Gao, Jianfeng and Celikyilmaz, Asli},
  journal={Transactions of the Association for Computational Linguistics},
  volume={11},
  pages={652--670},
  year={2023},
  publisher={MIT Press One Broadway, 12th Floor, Cambridge, Massachusetts 02142, USA}
}

@inproceedings{groeneveld2024olmo,
    title = "{OLM}o: Accelerating the Science of Language Models",
    author = "Groeneveld, Dirk  and
      Beltagy, Iz  and
      Walsh, Evan  and
      Bhagia, Akshita  and
      Kinney, Rodney  and
      Tafjord, Oyvind  and
      Jha, Ananya  and
      Ivison, Hamish  and
      Magnusson, Ian  and
      Wang, Yizhong  and
      Arora, Shane  and
      Atkinson, David  and
      Authur, Russell  and
      Chandu, Khyathi  and
      Cohan, Arman  and
      Dumas, Jennifer  and
      Elazar, Yanai  and
      Gu, Yuling  and
      Hessel, Jack  and
      Khot, Tushar  and
      Merrill, William  and
      Morrison, Jacob  and
      Muennighoff, Niklas  and
      Naik, Aakanksha  and
      Nam, Crystal  and
      Peters, Matthew  and
      Pyatkin, Valentina  and
      Ravichander, Abhilasha  and
      Schwenk, Dustin  and
      Shah, Saurabh  and
      Smith, William  and
      Strubell, Emma  and
      Subramani, Nishant  and
      Wortsman, Mitchell  and
      Dasigi, Pradeep  and
      Lambert, Nathan  and
      Richardson, Kyle  and
      Zettlemoyer, Luke  and
      Dodge, Jesse  and
      Lo, Kyle  and
      Soldaini, Luca  and
      Smith, Noah  and
      Hajishirzi, Hannaneh",
    editor = "Ku, Lun-Wei  and
      Martins, Andre  and
      Srikumar, Vivek",
    booktitle = "Proceedings of the 62nd Annual Meeting of the {A}ssociation for {C}omputational {L}inguistics (Volume 1: Long Papers)",
    month = aug,
    year = "2024",
    address = "Bangkok, Thailand",
    publisher = "Association for Computational Linguistics",
    url = "https://aclanthology.org/2024.acl-long.841/",
    doi = "10.18653/v1/2024.acl-long.841",
    pages = "15789--15809"
}

@article{piantadosi2022meaning,
  title={Meaning without reference in large language models},
  author={Piantadosi, Steven T and Hill, Felix},
  journal={arXiv preprint arXiv:2208.02957},
  year={2022}
}

@article{piantadosi2023modern,
  title={Modern language models refute {Chomsky}'s approach to language},
  author={Piantadosi, Steven},
  journal={Lingbuzz Preprint, lingbuzz},
  volume={7180},
  year={2023}
}

@inproceedings{bender2020climbing,
  title={Climbing towards {NLU}: On meaning, form, and understanding in the age of data},
  author={Bender, Emily M and Koller, Alexander},
  booktitle={Proceedings of the 58th annual meeting of the association for computational linguistics},
  pages={5185--5198},
  year={2020}
}

@article{cooper1975world,
  title={World order},
  author={Cooper, William E and Ross, John R},
  journal={Papers from the parasession on functionalism},
  volume={11},
  pages={63--111},
  year={1975}
}

@misc{NYT_v_OpenAI_2023,
  author       = {{New York Times Co. v. Microsoft Corp.}},
  title        = {Complaint},
  howpublished = {No. 1:23-cv-11195 (S.D.N.Y. filed Dec. 27, 2023)},
  year         = {2023}
}

@inproceedings{lasri2022subject,
    title = "Subject Verb Agreement Error Patterns in Meaningless Sentences: Humans vs. {BERT}",
    author = "Lasri, Karim  and
      Seminck, Olga  and
      Lenci, Alessandro  and
      Poibeau, Thierry",
    editor = "Calzolari, Nicoletta  and
      Huang, Chu-Ren  and
      Kim, Hansaem  and
      Pustejovsky, James  and
      Wanner, Leo  and
      Choi, Key-Sun  and
      Ryu, Pum-Mo  and
      Chen, Hsin-Hsi  and
      Donatelli, Lucia  and
      Ji, Heng  and
      Kurohashi, Sadao  and
      Paggio, Patrizia  and
      Xue, Nianwen  and
      Kim, Seokhwan  and
      Hahm, Younggyun  and
      He, Zhong  and
      Lee, Tony Kyungil  and
      Santus, Enrico  and
      Bond, Francis  and
      Na, Seung-Hoon",
    booktitle = "Proceedings of the 29th International Conference on Computational Linguistics",
    month = oct,
    year = "2022",
    address = "Gyeongju, Republic of Korea",
    publisher = "International Committee on Computational Linguistics",
    url = "https://aclanthology.org/2022.coling-1.4/",
    pages = "37--43"
}

@article{soldainiDolmaOpenCorpus2024,
  title={Dolma: An open corpus of three trillion tokens for language model pretraining research},
  author={Soldaini, Luca and Kinney, Rodney and Bhagia, Akshita and Schwenk, Dustin and Atkinson, David and Authur, Russell and Bogin, Ben and Chandu, Khyathi and Dumas, Jennifer and Elazar, Yanai and others},
  journal={arXiv preprint arXiv:2402.00159},
  year={2024}
}

@article{yu2007rapid,
  title={Rapid word learning under uncertainty via cross-situational statistics},
  author={Yu, Chen and Smith, Linda B},
  journal={Psychological Science},
  volume={18},
  number={5},
  pages={414--420},
  year={2007},
  publisher={SAGE Publications Sage CA: Los Angeles, CA}
}

@article{houghtonTaskdependentConsequencesDisfluency2024,
	title = {Task-dependent consequences of disfluency in perception of native and non-native speech},
	author = {Houghton, Zachary and Kato, Misaki and Baese-Berk, Melissa and Vaughn, Charlotte},
	year = {2024},
	journal = {Applied Psycholinguistics},
	volume = {45},
	number = {1},
	pages = {64--80},
	doi = {10.1017/S0142716423000486},
	url = {https://www.cambridge.org/core/journals/applied-psycholinguistics/article/taskdependent-consequences-of-disfluency-in-perception-of-native-and-nonnative-speech/24E2657CBFAEAE3A2BC7A2493983732F},
	langid = {en}
}

@inproceedings{li2021neural,
  title={Are neural networks extracting linguistic properties or memorizing training data? an observation with a multilingual probe for predicting tense},
  author={Li, Bingzhi and Wisniewski, Guillaume},
  booktitle={EACL 2021},
  year={2021}
}

@article{li2023assessing,
  title={Assessing the capacity of transformer to abstract syntactic representations: A contrastive analysis based on long-distance agreement},
  author={Li, Bingzhi and Wisniewski, Guillaume and Crabb{\'e}, Beno{\^\i}t},
  journal={Transactions of the Association for Computational Linguistics},
  volume={11},
  pages={18--33},
  year={2023},
  publisher={MIT Press One Broadway, 12th Floor, Cambridge, Massachusetts 02142, USA}
}

@inproceedings{houghton2025role,
  title={The Role of Abstract Representations and Observed Preferences in the Ordering of Binomials in Large Language Models},
  author={Houghton, Zachary Nicholas and Sagae, Kenji and Morgan, Emily},
  booktitle={Proceedings of the 63rd Annual Meeting of the Association for Computational Linguistics (Volume 2: Short Papers)},
  pages={695--702},
  year={2025}
}

@misc{olmo20242,
      title={2 {OLMo} 2 Furious},
      author={{Team OLMo} and Pete Walsh and Luca Soldaini and Dirk Groeneveld and Kyle Lo and Shane Arora and Akshita Bhagia and Yuling Gu and Shengyi Huang and Matt Jordan and Nathan Lambert and Dustin Schwenk and Oyvind Tafjord and Taira Anderson and David Atkinson and Faeze Brahman and Christopher Clark and Pradeep Dasigi and Nouha Dziri and Allyson Ettinger and Michal Guerquin and David Heineman and Hamish Ivison and Pang Wei Koh and Jiacheng Liu and Saumya Malik and William Merrill and Lester James V. Miranda and Jacob Morrison and Tyler Murray and Crystal Nam and Jake Poznanski and Valentina Pyatkin and Aman Rangapur and Michael Schmitz and Sam Skjonsberg and David Wadden and Christopher Wilhelm and Michael Wilson and Luke Zettlemoyer and Ali Farhadi and Noah A. Smith and Hannaneh Hajishirzi},
      year={2025},
      eprint={2501.00656},
      archivePrefix={arXiv},
      primaryClass={cs.CL},
      url={https://arxiv.org/abs/2501.00656},
}

@article{barr2013random,
  title={Random effects structure for confirmatory hypothesis testing: Keep it maximal},
  author={Barr, Dale J and Levy, Roger and Scheepers, Christoph and Tily, Harry J},
  journal={Journal of Memory and Language},
  volume={68},
  number={3},
  pages={255--278},
  year={2013},
  publisher={Elsevier}
}

@phdthesis{houghton2025multi,
  title={Multi-Word Representations in Minds and Models: Investigating the Storage of Multi-Word Phrases in Humans and Large Language Models},
  author={Houghton, Zachary Nicholas},
  year={2025},
  school={University of California, Davis}
}

@article{Liu2024InfiniGram,
  title={Infini-gram: Scaling Unbounded n-gram Language Models to a Trillion Tokens},
  author={Liu, Jiacheng and Min, Sewon and Zettlemoyer, Luke and Choi, Yejin and Hajishirzi, Hannaneh},
  journal={arXiv preprint arXiv:2401.17377},
  year={2024},
  eprint={2401.17377},
  archivePrefix={arXiv},
  url={https://arxiv.org/abs/2401.17377}
}

@inproceedings{houghton2024frequencydependentpreferenceextremity,
	title = {Frequency-dependent preference extremity arises from a noisy-channel processing model},
	author = {Houghton, Zachary Nicholas and Morgan, Emily},
	booktitle = {Proceedings of the Annual Meeting of the Cognitive Science Society},
	year = {2024},
	volume = {46},
	url = {https://escholarship.org/uc/item/5bj443rz}
}

@misc{houghton2026exemplarsdisguisepure,
      title={Exemplars in Disguise: Pure Exemplar Models Mimic Abstraction-First Learning},
      author={Zachary Nicholas Houghton and Vsevolod Kapatsinski},
      year={2026},
      eprint={2608.00821},
      archivePrefix={arXiv},
      primaryClass={cs.CL},
      url={https://arxiv.org/abs/2608.00821}
}

@article{houghton2026everyone,
  title={Everyone Was Right: Lexical Representations in Language Models Are Both Abstract and Holistic},
  author={Houghton, Zachary Nicholas and Zhou, Yu and Pluth, Dan and Gurbani, Vijay K and Kapatsinski, Vsevolod},
  journal={arXiv preprint arXiv:2610.17538},
  year={2026}
}

@misc{houghton2026holisticstorageverbupphrases,
      title={The Holistic Storage of Verb+Up Phrases in Text-based and Audio-based Language Models}, 
      author={Zachary Nicholas Houghton and Yu Zhou and Dan Pluth and Jordan Hosier and Vijay K. Gurbani},
      year={2026},
      eprint={2606.13993},
      archivePrefix={arXiv},
      primaryClass={cs.CL},
      url={https://arxiv.org/abs/2606.13993}, 
}

@misc{pluth2026mechanisticinterpretabilityasrmodels,
      title={On the Interpretability of Whisper Encodings Using Sparse Autoencoders}, 
      author={Dan Pluth and Zachary Nicholas Houghton and Yu Zhou and Vijay K. Gurbani},
      year={2026},
      eprint={2605.12225},
      archivePrefix={arXiv},
      primaryClass={cs.CL},
      url={https://arxiv.org/abs/2605.12225}, 
}

@article{wood2011fast,
  title={Fast stable restricted maximum likelihood and marginal likelihood estimation of semiparametric generalized linear models},
  author={Wood, Simon N},
  journal={Journal of the Royal Statistical Society Series B: Statistical Methodology},
  volume={73},
  number={1},
  pages={3--36},
  year={2011},
  publisher={Oxford University Press}
}

@book{wood2017generalized,
  title={Generalized additive models: an introduction with R},
  author={Wood, Simon N},
  year={2017},
  publisher={Chapman and Hall/CRC}
}

@article{zhang2022opt,
  title={{OPT}: Open pre-trained transformer language models},
  author={Zhang, Susan and Roller, Stephen and Goyal, Naman and Artetxe, Mikel and Chen, Moya and Chen, Shuohui and Dewan, Christopher and Diab, Mona and Li, Xian and Lin, Xi Victoria and others},
  journal={arXiv preprint arXiv:2205.01068},
  year={2022}
}

@InProceedings{biderman2023pythia,
  title = 	 {Pythia: A Suite for Analyzing Large Language Models Across Training and Scaling},
  author =       {Biderman, Stella and Schoelkopf, Hailey and Anthony, Quentin Gregory and Bradley, Herbie and O'Brien, Kyle and Hallahan, Eric and Khan, Mohammad Aflah and Purohit, Shivanshu and Prashanth, Usvsn Sai and Raff, Edward and Skowron, Aviya and Sutawika, Lintang and Van Der Wal, Oskar},
  booktitle = 	 {Proceedings of the 40th International Conference on Machine Learning},
  pages = 	 {2397--2430},
  year = 	 {2023},
  editor = 	 {Krause, Andreas and Brunskill, Emma and Cho, Kyunghyun and Engelhardt, Barbara and Sabato, Sivan and Scarlett, Jonathan},
  volume = 	 {202},
  series = 	 {Proceedings of Machine Learning Research},
  month = 	 {23--29 Jul},
  publisher =    {PMLR},
  url = 	 {https://proceedings.mlr.press/v202/biderman23a.html},
}

@article{yang2025qwen3,
  title={Qwen3 Technical Report},
  author={Yang, An and others},
  journal={arXiv preprint arXiv:2505.09388},
  year={2025},
  eprint={2505.09388},
  archivePrefix={arXiv},
  url={https://arxiv.org/abs/2505.09388}
}

@book{james2021introduction,
  title={An Introduction to Statistical Learning: with Applications in {R}},
  author={James, Gareth and Witten, Daniela and Hastie, Trevor and Tibshirani, Robert},
  edition={2nd},
  series={Springer Texts in Statistics},
  year={2021},
  publisher={Springer}
}

@article{bock1986syntacticpersistencelanguage,
	title = {Syntactic persistence in language production},
	author = {Bock, J. Kathryn},
	year = {1986},
	month = {07},
	date = {1986-07-01},
	journal = {Cognitive Psychology},
	pages = {355--387},
	volume = {18},
	number = {3},
	doi = {10.1016/0010-0285(86)90004-6},
	url = {https://www.sciencedirect.com/science/article/pii/0010028586900046}
}

@article{meyer1971facilitationrecognizingpairs,
	title = {Facilitation in recognizing pairs of words: evidence of a dependence between retrieval operations.},
	author = {Meyer, David E. and Schvaneveldt, Roger W.},
	year = {1971},
	date = {1971},
	journal = {Journal of Experimental Psychology},
	pages = {227},
	volume = {90},
	number = {2},
	url = {https://psycnet.apa.org/record/1972-04123-001}
}

@inproceedings{lin-etal-2012-syntactic,
    title = "Syntactic Annotations for the {G}oogle {B}ooks {NG}ram Corpus",
    author = "Lin, Yuri  and
      Michel, Jean-Baptiste  and
      Aiden, Erez Lieberman  and
      Orwant, Jon  and
      Brockman, Will  and
      Petrov, Slav",
    editor = "Zhang, Min",
    booktitle = "Proceedings of the {ACL} 2012 System Demonstrations",
    month = jul,
    year = "2012",
    address = "Jeju Island, Korea",
    publisher = "Association for Computational Linguistics",
    url = "https://aclanthology.org/P12-3029/",
    pages = "169--174"
}

@misc{olmo2026olmo3,
      title={{Olmo 3}},
      author={{Team Olmo} and Allyson Ettinger and Amanda Bertsch and Bailey Kuehl and David Graham and David Heineman and Dirk Groeneveld and Faeze Brahman and Finbarr Timbers and Hamish Ivison and Jacob Morrison and Jake Poznanski and Kyle Lo and Luca Soldaini and Matt Jordan and Mayee Chen and Michael Noukhovitch and Nathan Lambert and Pete Walsh and Pradeep Dasigi and Robert Berry and Saumya Malik and Saurabh Shah and Scott Geng and Shane Arora and Shashank Gupta and Taira Anderson and Teng Xiao and Tyler Murray and Tyler Romero and Victoria Graf and Akari Asai and Akshita Bhagia and Alexander Wettig and Alisa Liu and Aman Rangapur and Chloe Anastasiades and Costa Huang and Dustin Schwenk and Harsh Trivedi and Ian Magnusson and Jaron Lochner and Jiacheng Liu and Lester James V. Miranda and Maarten Sap and Malia Morgan and Michael Schmitz and Michal Guerquin and Michael Wilson and Regan Huff and Ronan Le Bras and Rui Xin and Rulin Shao and Sam Skjonsberg and Shannon Zejiang Shen and Shuyue Stella Li and Tucker Wilde and Valentina Pyatkin and Will Merrill and Yapei Chang and Yuling Gu and Zhiyuan Zeng and Ashish Sabharwal and Luke Zettlemoyer and Pang Wei Koh and Ali Farhadi and Noah A. Smith and Hannaneh Hajishirzi},
      year={2026},
      eprint={2512.13961},
      archivePrefix={arXiv},
      primaryClass={cs.CL},
      url={https://arxiv.org/abs/2512.13961},
}

@inproceedings{ding-etal-2026-reading,
    title = "Reading Acquisition Order out of {B}aby{LM} Representations: Child-Scale Training Produces Developmentally Aligned Semantic Spaces",
    author = "Ding, Chenyi  and
      Houghton, Zachary Nicholas  and
      Jasbi, Masoud",
    editor = "Choshen, Leshem  and
      Cotterell, Ryan  and
      Gul, Mustafa Omer  and
      Jumelet, Jaap  and
      Linzen, Tal  and
      Mueller, Aaron  and
      Salhan, Suchir  and
      Shah, Raj Sanjay  and
      Warstadt, Alex  and
      Wilcox, Ethan Gotlieb",
    booktitle = "Proceedings of the Second {B}aby{LM} Workshop",
    month = oct,
    year = "2026",
    address = "Budapest, Hungary",
    publisher = "Association for Computational Linguistics",
    url = "https://aclanthology.org/2026.babylm-main.20/",
    doi = "10.18653/2026.babylm-main.20",
    pages = "250--259",
    ISBN = "979-8-89176-475-0"
}

@misc{jumelet2026blackbigboxestracing,
      title={Black Big Boxes: Tracing Adjective Order Preferences in Large Language Models},
      author={Jaap Jumelet and Lisa Bylinina and Willem Zuidema and Jakub Szymanik},
      year={2026},
      eprint={2407.02136},
      archivePrefix={arXiv},
      primaryClass={cs.CL},
      url={https://arxiv.org/abs/2407.02136},
}

@inproceedings{warstadt-etal-2023-findings,
    title = "Findings of the {B}aby{LM} Challenge: Sample-Efficient Pretraining on Developmentally Plausible Corpora",
    author = "Warstadt, Alex  and
      Mueller, Aaron  and
      Choshen, Leshem  and
      Wilcox, Ethan  and
      Zhuang, Chengxu  and
      Ciro, Juan  and
      Mosquera, Rafael  and
      Paranjabe, Bhargavi  and
      Williams, Adina  and
      Linzen, Tal  and
      Cotterell, Ryan",
    editor = "Warstadt, Alex  and
      Mueller, Aaron  and
      Choshen, Leshem  and
      Wilcox, Ethan  and
      Zhuang, Chengxu  and
      Ciro, Juan  and
      Mosquera, Rafael  and
      Paranjabe, Bhargavi  and
      Williams, Adina  and
      Linzen, Tal  and
      Cotterell, Ryan",
    booktitle = "Proceedings of the BabyLM Challenge at the 27th Conference on Computational Natural Language Learning",
    month = dec,
    year = "2023",
    address = "Singapore",
    publisher = "Association for Computational Linguistics",
    url = "https://aclanthology.org/2023.conll-babylm.1/",
    doi = "10.18653/v1/2023.conll-babylm.1",
    pages = "1--34"
}

\clearpage
\onecolumn
\raggedbottom
\appendix
\floatplacement{figure}{htbp}

\section{Explanation of Each of the Individual
Constraints}\label{app-constraint-defs}

An explanation of each constraint is given below, following
\citet{morgan2015modeling}. The name in parentheses is the label used
for that constraint in the tables and figures of this paper, and the
weight is the one estimated on human data by \citet{morgan2015modeling}.
For each binomial, a constraint is coded positive when the alphabetical
ordering satisfies it, negative when the nonalphabetical ordering
satisfies it, and zero when it favors neither ordering. The weight of
each constraint therefore describes how strongly that constraint drives
human ordering preferences.

\begin{itemize}
\tightlist
\item
  \textbf{Length} (Len, 0.152): the shorter word, measured in syllables,
  comes first, e.g., \emph{abused and neglected}.
\item
  \textbf{No Final Stress} (BStress, 0.360): the final syllable of the
  second word should not be stressed, e.g., \emph{abused and neglected}.
\item
  \textbf{Lapse} (Lapse, \(-0.194\)): avoid unstressed syllables in a
  row, e.g., \emph{FARMS and HAY-fields} rather than \emph{HAY-fields
  and FARMS}.
\item
  \textbf{Frequency} (Freq, 0.086): the more frequent word comes first,
  e.g., \emph{bride and groom}.
\item
  \textbf{Formal Markedness} (Form, 0.239): the word with the more
  general meaning or broader distribution comes first, e.g.,
  \emph{boards and two-by-fours}.
\item
  \textbf{Perceptual Markedness} (Percept, 0.249): elements more closely
  connected to the speaker come first. This constraint covers
  \citet{cooper1975world}'s \emph{Me First} constraint and a number of
  subconstraints, such as animates preceding inanimates and concrete
  words preceding abstract ones, e.g., \emph{deer and trees}.
\item
  \textbf{Power} (Power, 0.260): the more powerful or culturally
  prioritized word comes first, e.g., \emph{clergymen and parishioners}.
\item
  \textbf{Iconic/Scalar Sequencing} (Icon, 1.304): elements that exist
  in sequence are ordered in sequence, e.g., \emph{achieved and
  maintained}.
\item
  \textbf{Cultural Centrality} (Culture, 0.418): the more culturally
  central or common element comes first, e.g., \emph{oranges and
  grapefruits}.
\item
  \textbf{Intensity} (Intense, 0.019): the element with more intensity
  comes first, e.g., \emph{war and peace}.
\end{itemize}

\clearpage

\section{Models Scored}\label{app-models}

\begin{longtable}[t]{llr}

\toprule
Model & Family & Params (M)\\
\midrule
\endfirsthead
\multicolumn{3}{@{}l}{\textit{(continued)}}\\
\toprule
Model & Family & Params (M)\\
\midrule
\endhead

\endfoot
\endlastfoot
BabyLM 125M & babylm & 125\\
BabyLM 350M & babylm & 350\\
BabyLM 1.3B & babylm & 1,300\\
GPT-2 & gpt2 & 124\\
GPT-2 medium & gpt2 & 355\\
\addlinespace
GPT-2 large & gpt2 & 774\\
GPT-2 XL & gpt2 & 1,558\\
OLMo-2 1B & olmo & 1,000\\
OLMo-3 7B & olmo & 7,000\\
OLMo-7B & olmo & 7,000\\
\addlinespace
Pythia 70M & pythia & 70\\
Pythia 160M & pythia & 160\\
Pythia 410M & pythia & 410\\
Pythia 1B & pythia & 1,000\\
Pythia 1.4B & pythia & 1,400\\
\addlinespace
Pythia 2.8B & pythia & 2,800\\
Pythia 6.9B & pythia & 6,900\\
Qwen3 1.7B & qwen3 & 1,700\\
Qwen3 4B & qwen3 & 4,000\\
Qwen3 8B & qwen3 & 8,000\\*
\bottomrule

\caption{\label{tbl-models}The 20 base models scored, by family and
parameter count. All are base (non-instruct) checkpoints. Families are
included only where at least three sizes are available.}

\tabularnewline
\end{longtable}

\clearpage

\section{Constraint Collinearity}\label{app-vif}

\begin{table}[H]

\centering{

\centering\begingroup\fontsize{8}{10}\selectfont

\begin{tabular}[t]{lr}
\toprule
Constraint & VIF\\
\midrule
Form & 2.14\\
Percept & 1.66\\
Culture & 1.60\\
Power & 1.90\\
Intense & 1.63\\
\addlinespace
Freq & 2.44\\
Len & 1.45\\
Lapse & 3.07\\
BStress & 2.45\\
\bottomrule
\end{tabular}
\endgroup{}

}

\caption{\label{tbl-vif}Variance inflation factors for the nine
constraints over the 444-item set.}

\end{table}%

\clearpage

\section{Abstract Preference, Per Model}\label{app-abspref}

\begingroup\fontsize{8}{10}\selectfont

\begin{longtable}[t]{llrrrrr}

\toprule
Model & Family & Alone & P(b>0) & Controlled & P(b>0)  & Bigram\\
\midrule
\endfirsthead
\multicolumn{7}{@{}l}{\textit{(continued)}}\\
\toprule
Model & Family & Alone & P(b>0) & Controlled & P(b>0)  & Bigram\\
\midrule
\endhead

\endfoot
\endlastfoot
BabyLM 125M & babylm & 1.160 [$-$0.032, 2.396] & 97.2 & 0.769 [$-$0.449, 1.943] & 88.2 & 0.309 [0.138, 0.474]\\
BabyLM 350M & babylm & 0.663 [$-$0.782, 2.168] & 81.3 & 0.164 [$-$1.249, 1.706] & 58.0 & 0.434 [0.245, 0.635]\\
BabyLM 1.3B & babylm & 0.984 [$-$0.825, 2.750] & 86.2 & 0.094 [$-$1.615, 1.836] & 54.4 & 0.722 [0.472, 0.970]\\
GPT-2 & gpt2 & 1.726 [0.497, 3.004] &  & 1.438 [0.024, 2.736] &  & 0.256 [0.074, 0.424]\\
GPT-2 medium & gpt2 & 1.650 [0.460, 2.884] &  & 1.074 [$-$0.152, 2.347] & 95.7 & 0.440 [0.266, 0.615]\\
\addlinespace
GPT-2 large & gpt2 & 0.373 [$-$0.760, 1.448] & 75.1 & $-$0.024 [$-$1.147, 1.081] & 48.3 & 0.284 [0.122, 0.440]\\
GPT-2 XL & gpt2 & 0.586 [$-$0.534, 1.747] & 85.3 & 0.205 [$-$0.858, 1.293] & 65.3 & 0.290 [0.128, 0.441]\\
OLMo-2 1B & olmo & 0.664 [$-$0.391, 1.796] & 89.6 & 0.627 [$-$0.395, 1.645] & 87.9 & 0.036 [$-$0.139, 0.203]\\
OLMo-3 7B & olmo & 0.958 [0.066, 1.936] &  & 0.699 [$-$0.254, 1.621] & 92.5 & 0.201 [0.065, 0.340]\\
OLMo-7B & olmo & 1.654 [0.755, 2.540] &  & 1.407 [0.456, 2.331] &  & 0.153 [0.033, 0.279]\\
\addlinespace
Pythia 70M & pythia & 5.718 [3.657, 7.829] &  & 4.019 [2.054, 6.047] &  & 1.160 [0.908, 1.419]\\
Pythia 160M & pythia & 2.411 [0.935, 3.911] &  & 1.885 [0.353, 3.396] &  & 0.361 [0.169, 0.554]\\
Pythia 410M & pythia & 1.310 [0.196, 2.438] &  & 1.077 [$-$0.154, 2.274] & 95.6 & 0.197 [0.035, 0.383]\\
Pythia 1B & pythia & 1.033 [$-$0.033, 2.232] & 97.2 & 0.856 [$-$0.353, 2.026] & 92.1 & 0.144 [$-$0.007, 0.325]\\
Pythia 1.4B & pythia & 0.456 [$-$0.705, 1.547] & 78.0 & 0.170 [$-$0.896, 1.201] & 62.7 & 0.190 [0.034, 0.355]\\
\addlinespace
Pythia 2.8B & pythia & 1.108 [0.041, 2.159] &  & 0.729 [$-$0.271, 1.852] & 91.8 & 0.223 [0.073, 0.365]\\
Pythia 6.9B & pythia & 1.379 [0.412, 2.407] &  & 0.862 [$-$0.109, 1.833] & 95.9 & 0.403 [0.266, 0.532]\\
Qwen3 1.7B & qwen3 & 1.436 [0.317, 2.506] &  & 1.052 [$-$0.053, 2.154] & 96.9 & 0.313 [0.164, 0.478]\\
Qwen3 4B & qwen3 & 0.951 [$-$0.128, 1.955] & 96.0 & 0.624 [$-$0.446, 1.659] & 86.5 & 0.237 [0.072, 0.386]\\
Qwen3 8B & qwen3 & 1.793 [0.792, 2.712] &  & 1.611 [0.615, 2.558] &  & 0.172 [0.035, 0.305]\\*
\bottomrule

\caption{\label{tbl-abspref-full}Abstract preference coefficient for
each model, without and with the corpus bigram control. Each cell is the
posterior median with the 95\% credible interval (2.5th to 97.5th
percentile), and P(b\textgreater0) the proportion of posterior draws
above zero, given only where the interval includes zero. The final
column is the bigram coefficient from the controlled arm.}

\tabularnewline
\end{longtable}

\endgroup{}

\clearpage

\section{Pooled Abstract Preference Model}\label{app-abspref-pooled}

\begin{table}[H]

\centering{

\centering\begingroup\fontsize{8}{10}\selectfont

\begin{tabular}[t]{lrrlr}
\toprule
Term & Est & CI & P(b>0) & Rhat\\
\midrule
Intercept & $-$0.180 & {}[$-$0.280, $-$0.077] &  & 1.001\\
AbsPref & 1.097 & {}[0.496, 1.726] &  & 1.002\\
BigramLogOdds & 0.202 & {}[0.067, 0.338] &  & 1.001\\
log $\sigma$ (intercept) & 0.415 & {}[0.292, 0.544] &  & 1.002\\
SD Item: intercept & 0.872 & {}[0.808, 0.942] &  & 1.000\\
\addlinespace
SD model: intercept & 0.082 & {}[0.016, 0.153] &  & 1.002\\
SD model: AbsPref & 0.520 & {}[0.086, 0.979] &  & 1.002\\
SD model: BigramLogOdds & 0.240 & {}[0.162, 0.363] &  & 1.000\\
SD model: log $\sigma$ & 0.273 & {}[0.201, 0.396] &  & 1.001\\
Cor model: intercept, AbsPref & $-$0.020 & {}[$-$0.742, 0.748] &  & 1.001\\
\addlinespace
Cor model: intercept, BigramLogOdds & $-$0.069 & {}[$-$0.721, 0.596] &  & 1.005\\
Cor model: AbsPref, BigramLogOdds & 0.561 & {}[$-$0.183, 0.926] &  & 1.001\\
\bottomrule
\end{tabular}
\endgroup{}

}

\caption{\label{tbl-abspref-pooled}The pooled model
(Equation~\ref{eq-m3}), fit to all 20 language models at once with model
as a random effect. Est is the posterior median, CI the 95\% credible
interval (2.5th to 97.5th percentile), and P(b\textgreater0) the
proportion of posterior draws above zero, reported for the
population-level effects whose interval includes zero. The residual
standard deviation is modeled on the log scale.}

\end{table}%

\clearpage

\section{Constraint Coefficients, Per Model}\label{app-constraints}

\begingroup\fontsize{8}{10}\selectfont

\begin{longtable}[t]{llrrrr}

\toprule
Model & Constraint & Alone & P(b>0) & Controlled & P(b>0) \\
\midrule
\endfirsthead
\multicolumn{6}{@{}l}{\textit{(continued)}}\\
\toprule
Model & Constraint & Alone & P(b>0) & Controlled & P(b>0) \\
\midrule
\endhead

\endfoot
\endlastfoot
 & Form & $-$0.198 [$-$0.497, 0.104] & 8.5 & $-$0.199 [$-$0.497, 0.116] & 10.5\\
\nopagebreak
 & Percept & $-$0.100 [$-$0.342, 0.138] & 20.4 & $-$0.090 [$-$0.333, 0.153] & 23.5\\
\nopagebreak
 & Culture & 0.261 [0.029, 0.481] &  & 0.244 [0.021, 0.478] & \\
\nopagebreak
 & Power & $-$0.257 [$-$0.507, $-$0.025] &  & $-$0.245 [$-$0.487, $-$0.003] & \\
\nopagebreak
 & Intense & 0.193 [$-$0.051, 0.427] & 93.6 & 0.198 [$-$0.060, 0.433] & 93.2\\
\nopagebreak
 & Freq & 0.068 [$-$0.042, 0.181] & 88.8 & 0.068 [$-$0.038, 0.178] & 89.4\\
\nopagebreak
 & Len & 0.192 [0.014, 0.374] &  & 0.175 [$-$0.009, 0.363] & 96.9\\
\nopagebreak
 & Lapse & 0.466 [0.195, 0.745] &  & 0.445 [0.179, 0.700] & \\
\nopagebreak
\multirow[t]{-9}{*}{\raggedright\arraybackslash BabyLM 125M} & BStress & $-$0.997 [$-$1.441, $-$0.542] &  & $-$0.959 [$-$1.410, $-$0.521] & \\
\cmidrule{1-6}\pagebreak[0]
 & Form & $-$0.254 [$-$0.584, 0.079] & 6.5 & $-$0.234 [$-$0.571, 0.115] & 8.8\\
\nopagebreak
 & Percept & $-$0.331 [$-$0.581, $-$0.083] &  & $-$0.308 [$-$0.577, $-$0.037] & \\
\nopagebreak
 & Culture & 0.055 [$-$0.206, 0.316] & 66.7 & 0.053 [$-$0.216, 0.322] & 64.6\\
\nopagebreak
 & Power & $-$0.352 [$-$0.629, $-$0.086] &  & $-$0.341 [$-$0.634, $-$0.048] & \\
\nopagebreak
 & Intense & 0.047 [$-$0.229, 0.314] & 64.1 & 0.033 [$-$0.236, 0.319] & 59.3\\
\nopagebreak
 & Freq & 0.126 [0.005, 0.255] &  & 0.110 [$-$0.019, 0.236] & 95.2\\
\nopagebreak
 & Len & 0.167 [$-$0.027, 0.363] & 95.6 & 0.144 [$-$0.069, 0.363] & 90.5\\
\nopagebreak
 & Lapse & 0.451 [0.169, 0.748] &  & 0.447 [0.166, 0.734] & \\
\nopagebreak
\multirow[t]{-9}{*}{\raggedright\arraybackslash BabyLM 350M} & BStress & $-$0.663 [$-$1.171, $-$0.155] &  & $-$0.639 [$-$1.141, $-$0.150] & \\
\cmidrule{1-6}\pagebreak[0]
 & Form & $-$0.290 [$-$0.736, 0.140] & 9.1 & $-$0.265 [$-$0.724, 0.187] & 11.7\\
\nopagebreak
 & Percept & $-$0.323 [$-$0.657, 0.019] & 3.2 & $-$0.227 [$-$0.583, 0.122] & 9.9\\
\nopagebreak
 & Culture & $-$0.196 [$-$0.546, 0.145] & 13.2 & $-$0.244 [$-$0.598, 0.102] & 8.4\\
\nopagebreak
 & Power & $-$0.469 [$-$0.836, $-$0.108] &  & $-$0.444 [$-$0.816, $-$0.078] & \\
\nopagebreak
 & Intense & 0.177 [$-$0.166, 0.518] & 84.7 & 0.138 [$-$0.193, 0.492] & 78.0\\
\nopagebreak
 & Freq & 0.288 [0.128, 0.449] &  & 0.242 [0.076, 0.408] & \\
\nopagebreak
 & Len & 0.167 [$-$0.090, 0.444] & 89.8 & 0.075 [$-$0.204, 0.352] & 70.5\\
\nopagebreak
 & Lapse & 0.413 [0.025, 0.783] &  & 0.340 [$-$0.050, 0.730] & 95.8\\
\nopagebreak
\multirow[t]{-9}{*}{\raggedright\arraybackslash BabyLM 1.3B} & BStress & $-$0.492 [$-$1.136, 0.184] & 7.3 & $-$0.340 [$-$1.010, 0.317] & 15.8\\
\cmidrule{1-6}\pagebreak[0]
 & Form & 0.017 [$-$0.309, 0.378] & 53.9 & 0.033 [$-$0.271, 0.397] & 57.4\\
\nopagebreak
 & Percept & $-$0.265 [$-$0.519, $-$0.031] &  & $-$0.273 [$-$0.535, $-$0.009] & \\
\nopagebreak
 & Culture & 0.180 [$-$0.064, 0.446] & 92.3 & 0.206 [$-$0.054, 0.456] & 93.8\\
\nopagebreak
 & Power & 0.146 [$-$0.122, 0.433] & 85.6 & 0.196 [$-$0.093, 0.468] & 91.6\\
\nopagebreak
 & Intense & 0.104 [$-$0.154, 0.350] & 78.6 & 0.083 [$-$0.163, 0.354] & 73.2\\
\nopagebreak
 & Freq & 0.123 [0.006, 0.243] &  & 0.099 [$-$0.029, 0.225] & 92.9\\
\nopagebreak
 & Len & 0.269 [0.077, 0.458] &  & 0.250 [0.061, 0.434] & \\
\nopagebreak
 & Lapse & $-$0.017 [$-$0.294, 0.257] & 45.3 & $-$0.037 [$-$0.314, 0.255] & 40.2\\
\nopagebreak
\multirow[t]{-9}{*}{\raggedright\arraybackslash GPT-2} & BStress & $-$0.174 [$-$0.648, 0.315] & 23.5 & $-$0.164 [$-$0.645, 0.309] & 24.8\\
\cmidrule{1-6}\pagebreak[0]
 & Form & $-$0.080 [$-$0.407, 0.251] & 31.5 & 0.010 [$-$0.303, 0.294] & 52.7\\
\nopagebreak
 & Percept & $-$0.186 [$-$0.421, 0.070] & 7.3 & $-$0.136 [$-$0.365, 0.108] & 13.9\\
\nopagebreak
 & Culture & 0.103 [$-$0.160, 0.363] & 78.8 & 0.147 [$-$0.082, 0.378] & 89.4\\
\nopagebreak
 & Power & $-$0.006 [$-$0.261, 0.245] & 48.2 & 0.111 [$-$0.145, 0.376] & 79.3\\
\nopagebreak
 & Intense & 0.015 [$-$0.241, 0.269] & 54.5 & $-$0.042 [$-$0.276, 0.201] & 36.7\\
\nopagebreak
 & Freq & 0.086 [$-$0.028, 0.200] & 93.2 & 0.005 [$-$0.115, 0.125] & 53.4\\
\nopagebreak
 & Len & 0.421 [0.233, 0.612] &  & 0.331 [0.145, 0.523] & \\
\nopagebreak
 & Lapse & $-$0.154 [$-$0.436, 0.111] & 12.2 & $-$0.229 [$-$0.498, 0.036] & 4.5\\
\nopagebreak
\multirow[t]{-9}{*}{\raggedright\arraybackslash GPT-2 medium} & BStress & 0.121 [$-$0.328, 0.574] & 69.6 & 0.168 [$-$0.274, 0.633] & 76.2\\
\cmidrule{1-6}\pagebreak[0]
 & Form & 0.089 [$-$0.186, 0.368] & 72.8 & 0.071 [$-$0.213, 0.341] & 68.0\\
\nopagebreak
 & Percept & $-$0.177 [$-$0.387, 0.044] & 6.1 & $-$0.184 [$-$0.417, 0.034] & 5.1\\
\nopagebreak
 & Culture & $-$0.223 [$-$0.455, $-$0.003] &  & $-$0.231 [$-$0.455, 0.004] & 2.7\\
\nopagebreak
 & Power & $-$0.248 [$-$0.475, $-$0.022] &  & $-$0.264 [$-$0.499, $-$0.024] & \\
\nopagebreak
 & Intense & 0.121 [$-$0.101, 0.345] & 86.1 & 0.130 [$-$0.097, 0.364] & 85.8\\
\nopagebreak
 & Freq & 0.100 [$-$0.002, 0.203] & 97.3 & 0.112 [0.007, 0.222] & \\
\nopagebreak
 & Len & 0.208 [0.047, 0.366] &  & 0.222 [0.055, 0.393] & \\
\nopagebreak
 & Lapse & 0.087 [$-$0.134, 0.333] & 76.6 & 0.106 [$-$0.132, 0.340] & 80.8\\
\nopagebreak
\multirow[t]{-9}{*}{\raggedright\arraybackslash GPT-2 large} & BStress & 0.093 [$-$0.320, 0.495] & 67.3 & 0.082 [$-$0.328, 0.481] & 65.9\\
\cmidrule{1-6}\pagebreak[0]
 & Form & 0.114 [$-$0.154, 0.382] & 80.0 & 0.126 [$-$0.143, 0.406] & 81.8\\
\nopagebreak
 & Percept & $-$0.166 [$-$0.370, 0.047] & 6.7 & $-$0.153 [$-$0.365, 0.057] & 7.8\\
\nopagebreak
 & Culture & $-$0.223 [$-$0.442, $-$0.011] &  & $-$0.223 [$-$0.444, $-$0.005] & \\
\nopagebreak
 & Power & $-$0.044 [$-$0.278, 0.182] & 35.1 & $-$0.017 [$-$0.249, 0.210] & 44.2\\
\nopagebreak
 & Intense & 0.203 [$-$0.014, 0.416] & 96.5 & 0.180 [$-$0.048, 0.396] & 94.1\\
\nopagebreak
 & Freq & 0.140 [0.038, 0.237] &  & 0.126 [0.013, 0.233] & \\
\nopagebreak
 & Len & 0.301 [0.135, 0.462] &  & 0.286 [0.116, 0.454] & \\
\nopagebreak
 & Lapse & $-$0.172 [$-$0.397, 0.079] & 8.5 & $-$0.201 [$-$0.440, 0.031] & 4.4\\
\nopagebreak
\multirow[t]{-9}{*}{\raggedright\arraybackslash GPT-2 XL} & BStress & 0.177 [$-$0.219, 0.564] & 81.9 & 0.208 [$-$0.177, 0.627] & 85.0\\
\cmidrule{1-6}\pagebreak[0]
 & Form & $-$0.318 [$-$0.600, $-$0.025] &  & $-$0.351 [$-$0.645, $-$0.081] & \\
\nopagebreak
 & Percept & $-$0.195 [$-$0.423, 0.031] & 4.9 & $-$0.214 [$-$0.442, 0.030] & 4.2\\
\nopagebreak
 & Culture & $-$0.011 [$-$0.234, 0.235] & 46.5 & $-$0.028 [$-$0.254, 0.178] & 39.4\\
\nopagebreak
 & Power & 0.156 [$-$0.098, 0.412] & 87.5 & 0.111 [$-$0.128, 0.366] & 81.2\\
\nopagebreak
 & Intense & $-$0.080 [$-$0.307, 0.142] & 22.8 & $-$0.056 [$-$0.290, 0.168] & 30.5\\
\nopagebreak
 & Freq & 0.158 [0.054, 0.262] &  & 0.184 [0.079, 0.295] & \\
\nopagebreak
 & Len & 0.199 [0.024, 0.386] &  & 0.232 [0.048, 0.404] & \\
\nopagebreak
 & Lapse & $-$0.133 [$-$0.376, 0.146] & 17.2 & $-$0.115 [$-$0.360, 0.137] & 18.4\\
\nopagebreak
\multirow[t]{-9}{*}{\raggedright\arraybackslash OLMo-2 1B} & BStress & $-$0.090 [$-$0.520, 0.371] & 34.7 & $-$0.088 [$-$0.512, 0.329] & 34.5\\
\cmidrule{1-6}\pagebreak[0]
OLMo-3 7B & Form & $-$0.191 [$-$0.433, 0.049] & 6.0 & $-$0.190 [$-$0.440, 0.059] & 6.8\\
\cmidrule{1-6}\pagebreak[0]
OLMo-7B & Form & 0.082 [$-$0.150, 0.308] & 75.0 & 0.095 [$-$0.120, 0.305] & 81.1\\
\cmidrule{1-6}\pagebreak[0]
OLMo-3 7B & Percept & 0.038 [$-$0.148, 0.225] & 66.1 & 0.041 [$-$0.146, 0.234] & 66.3\\
\cmidrule{1-6}\pagebreak[0]
OLMo-7B & Percept & $-$0.036 [$-$0.198, 0.128] & 33.0 & $-$0.028 [$-$0.196, 0.139] & 36.3\\
\cmidrule{1-6}\pagebreak[0]
OLMo-3 7B & Culture & $-$0.103 [$-$0.298, 0.083] & 14.8 & $-$0.095 [$-$0.295, 0.091] & 16.2\\
\cmidrule{1-6}\pagebreak[0]
OLMo-7B & Culture & 0.024 [$-$0.140, 0.195] & 61.9 & 0.034 [$-$0.143, 0.211] & 64.6\\
\cmidrule{1-6}\pagebreak[0]
OLMo-3 7B & Power & $-$0.215 [$-$0.423, $-$0.017] &  & $-$0.223 [$-$0.444, $-$0.019] & \\
\cmidrule{1-6}\pagebreak[0]
OLMo-7B & Power & $-$0.041 [$-$0.217, 0.145] & 33.1 & $-$0.028 [$-$0.211, 0.155] & 38.5\\
\cmidrule{1-6}\pagebreak[0]
OLMo-3 7B & Intense & 0.003 [$-$0.170, 0.180] & 51.4 & 0.018 [$-$0.173, 0.208] & 57.4\\
\cmidrule{1-6}\pagebreak[0]
OLMo-7B & Intense & $-$0.051 [$-$0.214, 0.116] & 27.7 & $-$0.057 [$-$0.214, 0.120] & 25.7\\
\cmidrule{1-6}\pagebreak[0]
OLMo-3 7B & Freq & 0.118 [0.027, 0.210] &  & 0.120 [0.026, 0.216] & \\
\cmidrule{1-6}\pagebreak[0]
OLMo-7B & Freq & 0.077 [$-$0.007, 0.163] & 96.4 & 0.062 [$-$0.028, 0.150] & 90.6\\
\cmidrule{1-6}\pagebreak[0]
OLMo-3 7B & Len & 0.289 [0.150, 0.430] &  & 0.297 [0.149, 0.449] & \\
\cmidrule{1-6}\pagebreak[0]
OLMo-7B & Len & 0.370 [0.246, 0.499] &  & 0.360 [0.225, 0.498] & \\
\cmidrule{1-6}\pagebreak[0]
OLMo-3 7B & Lapse & 0.015 [$-$0.188, 0.210] & 56.0 & 0.024 [$-$0.199, 0.238] & 58.3\\
\cmidrule{1-6}\pagebreak[0]
OLMo-7B & Lapse & $-$0.260 [$-$0.444, $-$0.057] &  & $-$0.267 [$-$0.470, $-$0.060] & \\
\cmidrule{1-6}\pagebreak[0]
OLMo-3 7B & BStress & $-$0.363 [$-$0.707, $-$0.013] &  & $-$0.356 [$-$0.729, $-$0.013] & \\
\cmidrule{1-6}\pagebreak[0]
OLMo-7B & BStress & 0.020 [$-$0.306, 0.346] & 55.2 & 0.020 [$-$0.310, 0.335] & 54.4\\
\cmidrule{1-6}\pagebreak[0]
 & Form & $-$0.350 [$-$0.815, 0.102] & 6.9 & $-$0.213 [$-$0.660, 0.242] & 18.1\\
\nopagebreak
 & Percept & $-$0.409 [$-$0.753, $-$0.060] &  & $-$0.337 [$-$0.664, 0.008] & 2.8\\
\nopagebreak
 & Culture & 0.079 [$-$0.300, 0.439] & 66.2 & 0.128 [$-$0.250, 0.498] & 75.2\\
\nopagebreak
 & Power & $-$0.129 [$-$0.519, 0.250] & 25.2 & $-$0.057 [$-$0.458, 0.344] & 38.8\\
\nopagebreak
 & Intense & $-$0.181 [$-$0.553, 0.186] & 16.6 & $-$0.232 [$-$0.596, 0.128] & 10.5\\
\nopagebreak
 & Freq & 0.481 [0.298, 0.660] &  & 0.371 [0.187, 0.558] & \\
\nopagebreak
 & Len & 0.571 [0.254, 0.888] &  & 0.467 [0.131, 0.803] & \\
\nopagebreak
 & Lapse & 0.304 [$-$0.106, 0.717] & 92.3 & 0.175 [$-$0.229, 0.588] & 81.4\\
\nopagebreak
\multirow[t]{-9}{*}{\raggedright\arraybackslash Pythia 70M} & BStress & $-$0.104 [$-$0.827, 0.629] & 39.0 & $-$0.025 [$-$0.752, 0.675] & 47.0\\
\cmidrule{1-6}\pagebreak[0]
 & Form & $-$0.631 [$-$0.966, $-$0.297] &  & $-$0.619 [$-$0.944, $-$0.301] & \\
\nopagebreak
 & Percept & $-$0.344 [$-$0.612, $-$0.084] &  & $-$0.338 [$-$0.601, $-$0.068] & \\
\nopagebreak
 & Culture & $-$0.027 [$-$0.310, 0.250] & 42.6 & $-$0.022 [$-$0.306, 0.259] & 43.7\\
\nopagebreak
 & Power & $-$0.169 [$-$0.438, 0.094] & 10.9 & $-$0.163 [$-$0.442, 0.103] & 12.3\\
\nopagebreak
 & Intense & $-$0.308 [$-$0.578, $-$0.048] &  & $-$0.317 [$-$0.587, $-$0.048] & \\
\nopagebreak
 & Freq & 0.379 [0.244, 0.510] &  & 0.366 [0.232, 0.503] & \\
\nopagebreak
 & Len & 0.324 [0.127, 0.528] &  & 0.314 [0.107, 0.525] & \\
\nopagebreak
 & Lapse & $-$0.480 [$-$0.782, $-$0.195] &  & $-$0.494 [$-$0.794, $-$0.203] & \\
\nopagebreak
\multirow[t]{-9}{*}{\raggedright\arraybackslash Pythia 160M} & BStress & 0.406 [$-$0.099, 0.908] & 94.0 & 0.407 [$-$0.101, 0.924] & 94.0\\
\cmidrule{1-6}\pagebreak[0]
 & Form & 0.014 [$-$0.265, 0.312] & 53.9 & $-$0.036 [$-$0.337, 0.272] & 41.6\\
\nopagebreak
 & Percept & $-$0.127 [$-$0.340, 0.085] & 12.1 & $-$0.157 [$-$0.385, 0.076] & 9.1\\
\nopagebreak
 & Culture & $-$0.012 [$-$0.246, 0.213] & 46.2 & $-$0.030 [$-$0.252, 0.207] & 40.0\\
\nopagebreak
 & Power & $-$0.022 [$-$0.253, 0.210] & 42.0 & $-$0.051 [$-$0.280, 0.187] & 33.4\\
\nopagebreak
 & Intense & 0.373 [0.147, 0.599] &  & 0.385 [0.159, 0.607] & \\
\nopagebreak
 & Freq & 0.169 [0.055, 0.276] &  & 0.205 [0.090, 0.323] & \\
\nopagebreak
 & Len & 0.172 [0.004, 0.338] &  & 0.216 [0.040, 0.387] & \\
\nopagebreak
 & Lapse & 0.163 [$-$0.087, 0.415] & 89.6 & 0.208 [$-$0.042, 0.482] & 94.5\\
\nopagebreak
\multirow[t]{-9}{*}{\raggedright\arraybackslash Pythia 410M} & BStress & $-$0.235 [$-$0.669, 0.218] & 14.4 & $-$0.256 [$-$0.721, 0.163] & 12.5\\
\cmidrule{1-6}\pagebreak[0]
 & Form & 0.175 [$-$0.128, 0.460] & 86.8 & 0.095 [$-$0.218, 0.401] & 73.5\\
\nopagebreak
 & Percept & $-$0.113 [$-$0.343, 0.130] & 17.2 & $-$0.145 [$-$0.375, 0.074] & 9.4\\
\nopagebreak
 & Culture & $-$0.091 [$-$0.320, 0.158] & 22.4 & $-$0.108 [$-$0.341, 0.131] & 18.1\\
\nopagebreak
 & Power & $-$0.077 [$-$0.305, 0.156] & 26.2 & $-$0.112 [$-$0.381, 0.130] & 18.6\\
\nopagebreak
 & Intense & 0.227 [$-$0.007, 0.454] & 97.1 & 0.253 [0.019, 0.510] & \\
\nopagebreak
 & Freq & 0.092 [$-$0.015, 0.200] & 95.2 & 0.145 [0.026, 0.265] & \\
\nopagebreak
 & Len & 0.294 [0.129, 0.462] &  & 0.352 [0.172, 0.527] & \\
\nopagebreak
 & Lapse & 0.141 [$-$0.117, 0.410] & 85.8 & 0.196 [$-$0.054, 0.455] & 94.0\\
\nopagebreak
\multirow[t]{-9}{*}{\raggedright\arraybackslash Pythia 1B} & BStress & $-$0.250 [$-$0.707, 0.195] & 13.2 & $-$0.274 [$-$0.710, 0.152] & 10.8\\
\cmidrule{1-6}\pagebreak[0]
 & Form & 0.049 [$-$0.220, 0.331] & 64.1 & 0.012 [$-$0.261, 0.288] & 53.5\\
\nopagebreak
 & Percept & $-$0.255 [$-$0.463, $-$0.051] &  & $-$0.264 [$-$0.494, $-$0.050] & \\
\nopagebreak
 & Culture & $-$0.284 [$-$0.492, $-$0.058] &  & $-$0.293 [$-$0.501, $-$0.085] & \\
\nopagebreak
 & Power & 0.084 [$-$0.147, 0.315] & 75.6 & 0.057 [$-$0.177, 0.296] & 69.0\\
\nopagebreak
 & Intense & 0.036 [$-$0.193, 0.251] & 62.8 & 0.049 [$-$0.168, 0.262] & 67.2\\
\nopagebreak
 & Freq & 0.170 [0.071, 0.265] &  & 0.192 [0.079, 0.303] & \\
\nopagebreak
 & Len & 0.318 [0.154, 0.479] &  & 0.339 [0.170, 0.508] & \\
\nopagebreak
 & Lapse & $-$0.036 [$-$0.262, 0.193] & 38.2 & $-$0.017 [$-$0.254, 0.227] & 44.5\\
\nopagebreak
\multirow[t]{-9}{*}{\raggedright\arraybackslash Pythia 1.4B} & BStress & $-$0.247 [$-$0.639, 0.151] & 11.7 & $-$0.249 [$-$0.653, 0.146] & 10.5\\
\cmidrule{1-6}\pagebreak[0]
 & Form & $-$0.006 [$-$0.269, 0.262] & 48.1 & $-$0.019 [$-$0.287, 0.246] & 44.7\\
\nopagebreak
 & Percept & $-$0.057 [$-$0.261, 0.149] & 28.2 & $-$0.060 [$-$0.268, 0.137] & 28.9\\
\nopagebreak
 & Culture & $-$0.040 [$-$0.243, 0.166] & 36.1 & $-$0.051 [$-$0.261, 0.162] & 31.5\\
\nopagebreak
 & Power & $-$0.024 [$-$0.241, 0.189] & 41.7 & $-$0.029 [$-$0.241, 0.179] & 39.8\\
\nopagebreak
 & Intense & 0.070 [$-$0.144, 0.273] & 73.6 & 0.076 [$-$0.132, 0.279] & 76.3\\
\nopagebreak
 & Freq & 0.098 [$-$0.002, 0.197] & 97.2 & 0.107 [0.007, 0.201] & \\
\nopagebreak
 & Len & 0.210 [0.055, 0.365] &  & 0.225 [0.065, 0.387] & \\
\nopagebreak
 & Lapse & 0.133 [$-$0.086, 0.362] & 87.8 & 0.128 [$-$0.095, 0.350] & 87.3\\
\nopagebreak
\multirow[t]{-9}{*}{\raggedright\arraybackslash Pythia 2.8B} & BStress & $-$0.311 [$-$0.680, 0.054] & 5.3 & $-$0.319 [$-$0.723, 0.055] & 5.0\\
\cmidrule{1-6}\pagebreak[0]
 & Form & 0.016 [$-$0.211, 0.244] & 55.9 & 0.053 [$-$0.179, 0.292] & 67.3\\
\nopagebreak
 & Percept & $-$0.087 [$-$0.258, 0.089] & 16.0 & $-$0.064 [$-$0.246, 0.115] & 24.6\\
\nopagebreak
 & Culture & $-$0.183 [$-$0.374, 0.010] & 3.0 & $-$0.172 [$-$0.366, 0.027] & 4.4\\
\nopagebreak
 & Power & $-$0.022 [$-$0.213, 0.166] & 40.8 & 0.004 [$-$0.195, 0.206] & 51.4\\
\nopagebreak
 & Intense & 0.139 [$-$0.055, 0.319] & 92.3 & 0.119 [$-$0.077, 0.300] & 88.9\\
\nopagebreak
 & Freq & 0.164 [0.077, 0.254] &  & 0.136 [0.044, 0.231] & \\
\nopagebreak
 & Len & 0.310 [0.179, 0.446] &  & 0.282 [0.136, 0.429] & \\
\nopagebreak
 & Lapse & 0.058 [$-$0.152, 0.252] & 70.4 & 0.016 [$-$0.196, 0.218] & 55.8\\
\nopagebreak
\multirow[t]{-9}{*}{\raggedright\arraybackslash Pythia 6.9B} & BStress & $-$0.030 [$-$0.372, 0.336] & 43.2 & 0.002 [$-$0.356, 0.352] & 50.5\\
\cmidrule{1-6}\pagebreak[0]
 & Form & $-$0.130 [$-$0.410, 0.151] & 19.0 & $-$0.083 [$-$0.371, 0.202] & 28.3\\
\nopagebreak
 & Percept & 0.043 [$-$0.160, 0.259] & 65.6 & 0.068 [$-$0.124, 0.270] & 74.1\\
\nopagebreak
 & Culture & $-$0.275 [$-$0.500, $-$0.052] &  & $-$0.248 [$-$0.469, $-$0.036] & \\
\nopagebreak
 & Power & 0.167 [$-$0.059, 0.405] & 92.4 & 0.215 [$-$0.022, 0.463] & 96.4\\
\nopagebreak
 & Intense & 0.132 [$-$0.085, 0.356] & 88.8 & 0.112 [$-$0.108, 0.340] & 83.8\\
\nopagebreak
 & Freq & 0.222 [0.117, 0.323] &  & 0.184 [0.075, 0.294] & \\
\nopagebreak
 & Len & 0.258 [0.091, 0.424] &  & 0.223 [0.052, 0.390] & \\
\nopagebreak
 & Lapse & $-$0.026 [$-$0.267, 0.220] & 41.6 & $-$0.060 [$-$0.311, 0.190] & 31.8\\
\nopagebreak
\multirow[t]{-9}{*}{\raggedright\arraybackslash Qwen3 1.7B} & BStress & 0.052 [$-$0.373, 0.448] & 59.5 & 0.077 [$-$0.369, 0.491] & 62.5\\
\cmidrule{1-6}\pagebreak[0]
 & Form & $-$0.078 [$-$0.359, 0.191] & 29.1 & $-$0.083 [$-$0.354, 0.181] & 27.1\\
\nopagebreak
 & Percept & $-$0.056 [$-$0.263, 0.149] & 29.7 & $-$0.070 [$-$0.280, 0.141] & 25.3\\
\nopagebreak
 & Culture & $-$0.286 [$-$0.502, $-$0.063] &  & $-$0.290 [$-$0.508, $-$0.064] & \\
\nopagebreak
 & Power & 0.016 [$-$0.224, 0.251] & 55.4 & 0.021 [$-$0.227, 0.258] & 56.8\\
\nopagebreak
 & Intense & 0.109 [$-$0.092, 0.317] & 85.4 & 0.109 [$-$0.099, 0.317] & 84.1\\
\nopagebreak
 & Freq & 0.196 [0.094, 0.299] &  & 0.205 [0.094, 0.321] & \\
\nopagebreak
 & Len & 0.263 [0.105, 0.409] &  & 0.269 [0.101, 0.436] & \\
\nopagebreak
 & Lapse & $-$0.080 [$-$0.304, 0.154] & 24.8 & $-$0.066 [$-$0.305, 0.154] & 29.7\\
\nopagebreak
\multirow[t]{-9}{*}{\raggedright\arraybackslash Qwen3 4B} & BStress & 0.117 [$-$0.287, 0.500] & 72.3 & 0.118 [$-$0.274, 0.528] & 72.0\\
\cmidrule{1-6}\pagebreak[0]
 & Form & $-$0.005 [$-$0.249, 0.230] & 48.1 & 0.001 [$-$0.247, 0.242] & 50.2\\
\nopagebreak
 & Percept & 0.061 [$-$0.125, 0.248] & 74.2 & 0.061 [$-$0.129, 0.249] & 73.2\\
\nopagebreak
 & Culture & 0.004 [$-$0.183, 0.194] & 51.9 & $-$0.002 [$-$0.184, 0.187] & 49.1\\
\nopagebreak
 & Power & 0.030 [$-$0.170, 0.221] & 61.5 & 0.015 [$-$0.196, 0.214] & 55.2\\
\nopagebreak
 & Intense & $-$0.076 [$-$0.270, 0.112] & 22.1 & $-$0.061 [$-$0.254, 0.129] & 26.7\\
\nopagebreak
 & Freq & 0.046 [$-$0.048, 0.139] & 83.9 & 0.056 [$-$0.035, 0.152] & 88.4\\
\nopagebreak
 & Len & 0.371 [0.224, 0.517] &  & 0.378 [0.242, 0.526] & \\
\nopagebreak
 & Lapse & 0.169 [$-$0.034, 0.378] & 94.9 & 0.172 [$-$0.041, 0.378] & 94.5\\
\nopagebreak
\multirow[t]{-9}{*}{\raggedright\arraybackslash Qwen3 8B} & BStress & $-$0.302 [$-$0.650, 0.037] & 4.0 & $-$0.294 [$-$0.661, 0.063] & 5.2\\*
\bottomrule

\caption{\label{tbl-constraints-full}Per-constraint coefficients for
each model, without and with the corpus bigram control, one row per
model and constraint. Each cell is the posterior median with the 95\%
credible interval (2.5th to 97.5th percentile); P(b\textgreater0) is the
proportion of posterior draws above zero, given only where the interval
includes zero. Icon is omitted: it is zero for every item in this set
and so cannot be estimated.}

\tabularnewline
\end{longtable}

\endgroup{}

\clearpage

\section{Length Is Not a Proxy for Token Count}\label{app-tok}

A language model receives tokens which may obscure the existence of
syllables. As such, one possible explanation for length is that it is a
hidden effect of tokenization (perhaps words with more syllables are
tokenized into a greater number of tokens). To test that, we added a
token-count term to the bigram-controlled constraint model, defined to
parallel Len:

\begin{flalign}
\text{Tok} &= n_{\text{tokens}}(w_{2}) - n_{\text{tokens}}(w_{1})
  && \nonumber \\[-3pt]
\text{Len} &= n_{\text{syllables}}(w_{2}) - n_{\text{syllables}}(w_{1})
  && \label{eq-tok}
\end{flalign}

a positive value of either favors the alphabetically first word. Unlike
every other constraint, Tok is specific to each model, since each
tokenizes with its own vocabulary; the nouns are counted as they appear
in the scored string, with a leading space. On our items, the 20 models
fall into only four groups with identical token counts: Pythia matches
OLMo-7B, and OLMo-2 and OLMo-3 match Qwen3.

The result for length holds across every model with token count
included: it stays positive in all 20 of them (Table~\ref{tbl-tok}), so
it is not standing in for a difference in tokenization. Token count is
meaningful in 13 models, but its direction follows the tokenizer rather
than the model: it is meaningfully positive in 7 and meaningfully
negative in 6.

The two constraints agree only loosely. Over the 444 items they
correlate at 0.26 to 0.31 depending on the tokenizer, so they can
disagree item by item: \emph{brooks and earthquakes} has Len \(= +1\)
because \emph{brooks} is the shorter word in syllables, but Tok \(= -1\)
under the GPT-2 tokenizer, where \emph{brooks} takes two tokens and
\emph{earthquakes} one.

\begingroup\fontsize{8}{10}\selectfont

\begin{longtable}[t]{lrrrr}

\toprule
Model & Tok & P(b>0) & Len & P(b>0) \\
\midrule
\endfirsthead
\multicolumn{5}{@{}l}{\textit{(continued)}}\\
\toprule
Model & Tok & P(b>0) & Len & P(b>0) \\
\midrule
\endhead

\endfoot
\endlastfoot
BabyLM 125M & $-$0.350 [$-$0.535, $-$0.164] &  & 0.264 [0.084, 0.454] & \\
BabyLM 350M & $-$0.518 [$-$0.710, $-$0.312] &  & 0.270 [0.064, 0.482] & \\
BabyLM 1.3B & $-$0.451 [$-$0.726, $-$0.179] &  & 0.177 [$-$0.097, 0.457] & 89.3\\
GPT-2 & 0.423 [0.179, 0.696] &  & 0.193 [$-$0.016, 0.384] & 96.3\\
GPT-2 medium & 0.312 [0.070, 0.558] &  & 0.299 [0.106, 0.480] & \\
\addlinespace
GPT-2 large & 0.361 [0.136, 0.595] &  & 0.165 [0.002, 0.339] & \\
GPT-2 XL & 0.171 [$-$0.052, 0.402] & 93.3 & 0.254 [0.084, 0.418] & \\
OLMo-2 1B & $-$0.402 [$-$0.663, $-$0.163] &  & 0.274 [0.094, 0.447] & \\
OLMo-3 7B & $-$0.219 [$-$0.425, $-$0.015] &  & 0.328 [0.166, 0.477] & \\
OLMo-7B & 0.082 [$-$0.104, 0.265] & 79.9 & 0.347 [0.204, 0.481] & \\
\addlinespace
Pythia 70M & 0.541 [0.134, 0.965] &  & 0.352 [0.020, 0.692] & \\
Pythia 160M & 0.485 [0.218, 0.740] &  & 0.221 [0.009, 0.430] & \\
Pythia 410M & 0.287 [0.068, 0.517] &  & 0.152 [$-$0.034, 0.323] & 94.4\\
Pythia 1B & 0.050 [$-$0.190, 0.289] & 66.1 & 0.341 [0.157, 0.511] & \\
Pythia 1.4B & 0.058 [$-$0.158, 0.281] & 69.8 & 0.339 [0.160, 0.512] & \\
\addlinespace
Pythia 2.8B & 0.298 [0.090, 0.503] &  & 0.159 [0.003, 0.331] & \\
Pythia 6.9B & 0.004 [$-$0.172, 0.190] & 52.0 & 0.274 [0.125, 0.422] & \\
Qwen3 1.7B & $-$0.165 [$-$0.425, 0.084] & 9.2 & 0.236 [0.072, 0.432] & \\
Qwen3 4B & $-$0.460 [$-$0.682, $-$0.235] &  & 0.334 [0.167, 0.496] & \\
Qwen3 8B & $-$0.198 [$-$0.396, 0.006] & 2.9 & 0.410 [0.260, 0.561] & \\*
\bottomrule

\caption{\label{tbl-tok}Token count and length in the same model, one
row per model. Each cell is the posterior median with the 95\% credible
interval, and P(b\textgreater0) the proportion of posterior draws above
zero, given only where the interval includes zero. Length stays positive
in every model with token count in the model alongside it.}

\tabularnewline
\end{longtable}

\endgroup{}

\clearpage

\section{Attention Check Stimuli}\label{app-checks}

\begin{table}[H]

\centering{

\centering\begingroup\fontsize{8}{10}\selectfont

\begin{tabular}[t]{rll}
\toprule
\# & Conventional ordering & Alphabetical?\\
\midrule
1 & rock and roll & Yes\\
2 & arts and crafts & Yes\\
3 & crime and punishment & Yes\\
4 & bread and butter & Yes\\
5 & law and order & Yes\\
\addlinespace
6 & rank and file & No\\
7 & trial and error & No\\
8 & nooks and crannies & No\\
9 & dollars and cents & No\\
10 & odds and ends & No\\
\bottomrule
\end{tabular}
\endgroup{}

}

\caption{\label{tbl-checks}The attention checks. Each is a frozen
binomial with a conventional ordering that is not in doubt. Whether that
ordering is also the alphabetical one is counterbalanced, so a
participant who always chose the alphabetically first word would score
half of them and be excluded.}

\end{table}%

\clearpage

\section{Model Preferences as a Predictor of Human
Choices}\label{app-human}

\begingroup\fontsize{8}{10}\selectfont

\begin{longtable}[t]{llrrr}

\toprule
Model & Family & Est & CI & P(b>0)\\
\midrule
\endfirsthead
\multicolumn{5}{@{}l}{\textit{(continued)}}\\
\toprule
Model & Family & Est & CI & P(b>0)\\
\midrule
\endhead

\endfoot
\endlastfoot
BabyLM 125M & babylm & 0.012 & {}[$-$0.039, 0.062] & 67.3\\
BabyLM 350M & babylm & $-$0.017 & {}[$-$0.072, 0.038] & 26.6\\
BabyLM 1.3B & babylm & $-$0.002 & {}[$-$0.055, 0.055] & 47.0\\
GPT-2 & gpt2 & 0.046 & {}[$-$0.002, 0.094] & 97.0\\
GPT-2 medium & gpt2 & 0.045 & {}[$-$0.005, 0.096] & 96.0\\
\addlinespace
GPT-2 large & gpt2 & 0.006 & {}[$-$0.045, 0.059] & 58.9\\
GPT-2 XL & gpt2 & 0.032 & {}[$-$0.017, 0.082] & 90.1\\
OLMo-2 1B & olmo & 0.099 & {}[0.049, 0.147] & \\
OLMo-3 7B & olmo & 0.076 & {}[0.025, 0.125] & \\
OLMo-7B & olmo & 0.078 & {}[0.025, 0.129] & \\
\addlinespace
Pythia 70M & pythia & 0.073 & {}[0.014, 0.131] & \\
Pythia 160M & pythia & 0.104 & {}[0.052, 0.157] & \\
Pythia 410M & pythia & 0.054 & {}[0.006, 0.103] & \\
Pythia 1B & pythia & 0.068 & {}[0.018, 0.117] & \\
Pythia 1.4B & pythia & 0.074 & {}[0.025, 0.123] & \\
\addlinespace
Pythia 2.8B & pythia & 0.071 & {}[0.022, 0.121] & \\
Pythia 6.9B & pythia & 0.133 & {}[0.085, 0.183] & \\
Qwen3 1.7B & qwen3 & 0.109 & {}[0.060, 0.159] & \\
Qwen3 4B & qwen3 & 0.103 & {}[0.053, 0.153] & \\
Qwen3 8B & qwen3 & 0.133 & {}[0.083, 0.183] & \\*
\bottomrule

\caption{\label{tbl-h2l-full}Human choices regressed on each model's
ordering preference, one model per row. The predictor is each model's
item-level preference scaled by its own standard deviation. Est is the
posterior median, CI the 95\% credible interval, and P(b\textgreater0)
the proportion of posterior draws above zero, given only where the
interval includes zero.}

\tabularnewline
\end{longtable}

\endgroup{}

\clearpage

\section{Abstract Preference Across Training, Per
Checkpoint}\label{app-exp3-brms}

\begingroup\fontsize{8}{10}\selectfont

\begin{longtable}[t]{lrrrr}

\toprule
Model & Tokens (M) & Est. & Error & Est./SD\\
\midrule
\endfirsthead
\multicolumn{5}{@{}l}{\textit{(continued)}}\\
\toprule
Model & Tokens (M) & Est. & Error & Est./SD\\
\midrule
\endhead

\endfoot
\endlastfoot
 & 39 & $-$0.085 & 0.068 & $-$0.340\\
\nopagebreak
 & 79 & $-$0.094 & 0.096 & $-$0.302\\
\nopagebreak
 & 118 & $-$0.283 & 0.109 & $-$0.777\\
\nopagebreak
 & 157 & 0.075 & 0.151 & 0.128\\
\nopagebreak
 & 236 & 0.203 & 0.315 & 0.174\\
\nopagebreak
 & 354 & 1.150 & 0.430 & 0.852\\
\nopagebreak
 & 511 & 1.028 & 0.456 & 0.704\\
\nopagebreak
 & 747 & 0.387 & 0.495 & 0.237\\
\nopagebreak
 & 1,062 & 0.992 & 0.523 & 0.566\\
\nopagebreak
 & 1,534 & 1.181 & 0.467 & 0.619\\
\nopagebreak
 & 2,202 & 0.173 & 0.482 & 0.096\\
\nopagebreak
 & 3,146 & 1.879 & 0.549 & 0.972\\
\nopagebreak
 & 4,522 & 1.249 & 0.537 & 0.616\\
\nopagebreak
\multirow[t]{-14}{*}{\raggedright\arraybackslash BabyLM 125M} & 6,527 & 1.288 & 0.598 & 0.618\\
\cmidrule{1-5}\pagebreak[0]
 & 39 & $-$0.127 & 0.083 & $-$0.385\\
\nopagebreak
 & 79 & 0.354 & 0.113 & 0.863\\
\nopagebreak
 & 118 & $-$0.004 & 0.147 & $-$0.006\\
\nopagebreak
 & 157 & 0.488 & 0.278 & 0.419\\
\nopagebreak
 & 236 & 0.010 & 0.426 & 0.007\\
\nopagebreak
 & 354 & $-$0.330 & 0.404 & $-$0.226\\
\nopagebreak
 & 511 & $-$0.285 & 0.401 & $-$0.173\\
\nopagebreak
 & 747 & $-$0.274 & 0.426 & $-$0.157\\
\nopagebreak
 & 1,062 & $-$0.279 & 0.460 & $-$0.148\\
\nopagebreak
 & 1,534 & 0.481 & 0.484 & 0.248\\
\nopagebreak
 & 2,202 & 1.101 & 0.562 & 0.535\\
\nopagebreak
 & 3,146 & 0.816 & 0.612 & 0.364\\
\nopagebreak
 & 4,522 & 0.475 & 0.710 & 0.193\\
\nopagebreak
\multirow[t]{-14}{*}{\raggedright\arraybackslash BabyLM 350M} & 6,527 & 0.830 & 0.763 & 0.319\\
\cmidrule{1-5}\pagebreak[0]
 & 99 & 0.787 & 0.140 & 1.121\\
\nopagebreak
 & 199 & 0.651 & 0.236 & 0.626\\
\nopagebreak
 & 298 & 1.143 & 0.353 & 0.783\\
\nopagebreak
 & 397 & 0.685 & 0.427 & 0.426\\
\nopagebreak
 & 596 & 0.687 & 0.406 & 0.427\\
\nopagebreak
 & 894 & 0.295 & 0.439 & 0.170\\
\nopagebreak
 & 1,291 & $-$0.472 & 0.453 & $-$0.270\\
\nopagebreak
 & 1,788 & $-$0.224 & 0.485 & $-$0.119\\
\nopagebreak
 & 2,682 & 0.019 & 0.505 & 0.010\\
\nopagebreak
 & 3,774 & 0.295 & 0.500 & 0.147\\
\nopagebreak
 & 5,463 & 0.969 & 0.547 & 0.431\\
\nopagebreak
 & 7,847 & 1.606 & 0.610 & 0.599\\
\nopagebreak
 & 11,323 & 1.508 & 0.732 & 0.441\\
\nopagebreak
\multirow[t]{-14}{*}{\raggedright\arraybackslash BabyLM 1.3B} & 16,290 & 1.495 & 0.877 & 0.370\\
\cmidrule{1-5}\pagebreak[0]
 & 0 & $-$0.318 & 0.256 & $-$0.140\\
\nopagebreak
 & 8,389 & 3.131 & 0.777 & 1.083\\
\nopagebreak
 & 16,777 & 2.194 & 0.730 & 0.816\\
\nopagebreak
 & 33,554 & 1.852 & 0.677 & 0.909\\
\nopagebreak
 & 58,720 & 1.231 & 0.560 & 0.626\\
\nopagebreak
 & 100,663 & 2.042 & 0.583 & 1.003\\
\nopagebreak
 & 176,161 & 0.709 & 0.560 & 0.365\\
\nopagebreak
 & 310,378 & 0.765 & 0.585 & 0.412\\
\nopagebreak
 & 511,705 & 1.665 & 0.485 & 0.898\\
\nopagebreak
 & 872,415 & 0.481 & 0.535 & 0.259\\
\nopagebreak
 & 1,484,784 & 0.981 & 0.525 & 0.530\\
\nopagebreak
 & 2,491,417 & 2.532 & 0.480 & 1.322\\
\nopagebreak
 & 4,194,304 & 1.885 & 0.455 & 1.044\\
\nopagebreak
 & 7,038,042 & 1.445 & 0.506 & 0.798\\
\nopagebreak
\multirow[t]{-15}{*}{\raggedright\arraybackslash OLMo-3 7B} & 11,859,931 & 1.560 & 0.447 & 0.888\\
\cmidrule{1-5}\pagebreak[0]
 & 0 & $-$0.069 & 0.262 & $-$0.109\\
\nopagebreak
 & 2 & $-$0.069 & 0.262 & $-$0.109\\
\nopagebreak
 & 4 & $-$0.085 & 0.238 & $-$0.135\\
\nopagebreak
 & 8 & $-$0.091 & 0.251 & $-$0.146\\
\nopagebreak
 & 34 & $-$0.340 & 0.147 & $-$0.782\\
\nopagebreak
 & 268 & 0.401 & 0.264 & 0.613\\
\nopagebreak
 & 2,097 & 2.165 & 0.524 & 1.068\\
\nopagebreak
 & 14,680 & 4.256 & 0.772 & 2.035\\
\nopagebreak
 & 29,360 & 1.986 & 0.638 & 0.880\\
\nopagebreak
 & 54,526 & 3.645 & 0.608 & 1.610\\
\nopagebreak
 & 85,983 & 2.067 & 0.639 & 0.884\\
\nopagebreak
 & 134,218 & 2.127 & 0.658 & 0.908\\
\nopagebreak
 & 201,327 & 3.256 & 0.653 & 1.324\\
\nopagebreak
\multirow[t]{-14}{*}{\raggedright\arraybackslash Pythia 160M} & 299,893 & 2.477 & 0.723 & 0.590\\
\cmidrule{1-5}\pagebreak[0]
 & 0 & $-$0.843 & 0.260 & $-$1.278\\
\nopagebreak
 & 2 & $-$0.843 & 0.260 & $-$1.278\\
\nopagebreak
 & 4 & $-$0.780 & 0.255 & $-$1.182\\
\nopagebreak
 & 8 & $-$0.800 & 0.271 & $-$1.229\\
\nopagebreak
 & 34 & $-$0.443 & 0.131 & $-$1.319\\
\nopagebreak
 & 268 & $-$0.075 & 0.223 & $-$0.110\\
\nopagebreak
 & 2,097 & 0.737 & 0.536 & 0.411\\
\nopagebreak
 & 14,680 & 3.533 & 0.727 & 1.610\\
\nopagebreak
 & 29,360 & 3.377 & 0.673 & 1.479\\
\nopagebreak
 & 54,526 & 4.243 & 0.585 & 1.974\\
\nopagebreak
 & 85,983 & 1.250 & 0.642 & 0.570\\
\nopagebreak
 & 134,218 & 2.983 & 0.536 & 1.381\\
\nopagebreak
 & 201,327 & 1.570 & 0.581 & 0.719\\
\nopagebreak
\multirow[t]{-14}{*}{\raggedright\arraybackslash Pythia 410M} & 299,893 & 1.352 & 0.583 & 0.616\\
\cmidrule{1-5}\pagebreak[0]
 & 0 & 0.255 & 0.253 & 0.410\\
\nopagebreak
 & 2 & 0.255 & 0.253 & 0.410\\
\nopagebreak
 & 4 & 0.225 & 0.233 & 0.362\\
\nopagebreak
 & 8 & 0.182 & 0.232 & 0.296\\
\nopagebreak
 & 34 & $-$0.301 & 0.113 & $-$1.032\\
\nopagebreak
 & 268 & 1.240 & 0.304 & 1.611\\
\nopagebreak
 & 2,097 & 0.475 & 0.544 & 0.258\\
\nopagebreak
 & 14,680 & 3.637 & 0.623 & 1.789\\
\nopagebreak
 & 29,360 & 0.661 & 0.672 & 0.336\\
\nopagebreak
 & 54,526 & 2.367 & 0.537 & 1.180\\
\nopagebreak
 & 85,983 & 0.772 & 0.598 & 0.385\\
\nopagebreak
 & 134,218 & 2.035 & 0.533 & 1.039\\
\nopagebreak
 & 201,327 & 0.073 & 0.554 & 0.037\\
\nopagebreak
\multirow[t]{-14}{*}{\raggedright\arraybackslash Pythia 1.4B} & 299,893 & 0.467 & 0.534 & 0.244\\*
\bottomrule

\caption{\label{tbl-exp3-brms}Abstract preference estimates from the
per-checkpoint brms fits. Est./\(\sigma\) is the estimate in units of
the residual standard deviation, which is the quantity plotted in
Figure~\ref{fig-trajectory}.}

\tabularnewline
\end{longtable}

\endgroup{}

\clearpage

\section{GAM Smooth Summaries}\label{app-gam}

\begingroup\fontsize{8}{10}\selectfont

\begin{longtable}[t]{llrrl}

\toprule
Model & Constraint & EDF & F & p\\
\midrule
\endfirsthead
\multicolumn{5}{@{}l}{\textit{(continued)}}\\
\toprule
Model & Constraint & EDF & F & p\\
\midrule
\endhead

\endfoot
\endlastfoot
 & Form & 4.76 & 9.31 & < 0.001\\
\nopagebreak
 & Percept & 4.89 & 121.37 & < 0.001\\
\nopagebreak
 & Culture & 4.97 & 41.24 & < 0.001\\
\nopagebreak
 & Power & 4.94 & 329.26 & < 0.001\\
\nopagebreak
 & Intense & 4.91 & 64.90 & < 0.001\\
\nopagebreak
 & Freq & 4.98 & 319.66 & < 0.001\\
\nopagebreak
 & Len & 4.95 & 115.61 & < 0.001\\
\nopagebreak
 & Lapse & 4.84 & 194.69 & < 0.001\\
\nopagebreak
\multirow[t]{-9}{*}{\raggedright\arraybackslash BabyLM 1.3B} & BStress & 4.97 & 288.31 & < 0.001\\
\cmidrule{1-5}\pagebreak[0]
 & Form & 4.97 & 32.06 & < 0.001\\
\nopagebreak
 & Percept & 4.61 & 9.87 & < 0.001\\
\nopagebreak
 & Culture & 4.60 & 111.83 & < 0.001\\
\nopagebreak
 & Power & 4.96 & 134.15 & < 0.001\\
\nopagebreak
 & Intense & 4.92 & 99.09 & < 0.001\\
\nopagebreak
 & Freq & 4.99 & 105.81 & < 0.001\\
\nopagebreak
 & Len & 4.79 & 160.72 & < 0.001\\
\nopagebreak
 & Lapse & 4.98 & 431.71 & < 0.001\\
\nopagebreak
\multirow[t]{-9}{*}{\raggedright\arraybackslash BabyLM 125M} & BStress & 4.98 & 663.56 & < 0.001\\
\cmidrule{1-5}\pagebreak[0]
 & Form & 4.86 & 36.48 & < 0.001\\
\nopagebreak
 & Percept & 4.98 & 80.71 & < 0.001\\
\nopagebreak
 & Culture & 4.68 & 27.25 & < 0.001\\
\nopagebreak
 & Power & 4.93 & 250.37 & < 0.001\\
\nopagebreak
 & Intense & 4.96 & 73.30 & < 0.001\\
\nopagebreak
 & Freq & 4.96 & 110.94 & < 0.001\\
\nopagebreak
 & Len & 4.97 & 235.39 & < 0.001\\
\nopagebreak
 & Lapse & 4.96 & 333.76 & < 0.001\\
\nopagebreak
\multirow[t]{-9}{*}{\raggedright\arraybackslash BabyLM 350M} & BStress & 4.98 & 430.32 & < 0.001\\
\cmidrule{1-5}\pagebreak[0]
 & Form & 4.98 & 36.39 & < 0.001\\
\nopagebreak
 & Percept & 4.89 & 95.52 & < 0.001\\
\nopagebreak
 & Culture & 4.99 & 77.88 & < 0.001\\
\nopagebreak
 & Power & 4.97 & 75.53 & < 0.001\\
\nopagebreak
 & Intense & 4.75 & 12.00 & < 0.001\\
\nopagebreak
 & Freq & 4.98 & 315.00 & < 0.001\\
\nopagebreak
 & Len & 4.96 & 157.76 & < 0.001\\
\nopagebreak
 & Lapse & 4.98 & 302.53 & < 0.001\\
\nopagebreak
\multirow[t]{-9}{*}{\raggedright\arraybackslash OLMo-3 7B} & BStress & 4.97 & 473.22 & < 0.001\\
\cmidrule{1-5}\pagebreak[0]
 & Form & 4.67 & 51.24 & < 0.001\\
\nopagebreak
 & Percept & 4.65 & 38.40 & < 0.001\\
\nopagebreak
 & Culture & 4.86 & 97.29 & < 0.001\\
\nopagebreak
 & Power & 4.57 & 17.85 & < 0.001\\
\nopagebreak
 & Intense & 4.98 & 91.39 & < 0.001\\
\nopagebreak
 & Freq & 4.94 & 151.08 & < 0.001\\
\nopagebreak
 & Len & 4.96 & 295.48 & < 0.001\\
\nopagebreak
 & Lapse & 4.88 & 55.74 & < 0.001\\
\nopagebreak
\multirow[t]{-9}{*}{\raggedright\arraybackslash Pythia 1.4B} & BStress & 4.90 & 71.61 & < 0.001\\
\cmidrule{1-5}\pagebreak[0]
 & Form & 4.83 & 112.79 & < 0.001\\
\nopagebreak
 & Percept & 4.94 & 111.30 & < 0.001\\
\nopagebreak
 & Culture & 4.96 & 184.26 & < 0.001\\
\nopagebreak
 & Power & 4.89 & 85.09 & < 0.001\\
\nopagebreak
 & Intense & 4.96 & 106.54 & < 0.001\\
\nopagebreak
 & Freq & 4.87 & 611.45 & < 0.001\\
\nopagebreak
 & Len & 4.94 & 151.93 & < 0.001\\
\nopagebreak
 & Lapse & 4.97 & 85.33 & < 0.001\\
\nopagebreak
\multirow[t]{-9}{*}{\raggedright\arraybackslash Pythia 160M} & BStress & 4.92 & 11.06 & < 0.001\\
\cmidrule{1-5}\pagebreak[0]
 & Form & 4.64 & 11.35 & < 0.001\\
\nopagebreak
 & Percept & 4.90 & 99.79 & < 0.001\\
\nopagebreak
 & Culture & 4.97 & 242.56 & < 0.001\\
\nopagebreak
 & Power & 4.98 & 56.99 & < 0.001\\
\nopagebreak
 & Intense & 4.72 & 50.13 & < 0.001\\
\nopagebreak
 & Freq & 4.99 & 568.08 & < 0.001\\
\nopagebreak
 & Len & 4.99 & 238.45 & < 0.001\\
\nopagebreak
 & Lapse & 4.88 & 108.60 & < 0.001\\
\nopagebreak
\multirow[t]{-9}{*}{\raggedright\arraybackslash Pythia 410M} & BStress & 2.21 & 115.86 & < 0.001\\*
\bottomrule

\caption{\label{tbl-gam-smooth}GAM smooth summary for the constraint
trajectories. EDF = estimated degrees of freedom; p = p-value for the
s(tokens, by = constraint) smooth term.}

\tabularnewline
\end{longtable}

\endgroup{}

\end{document}